\PassOptionsToPackage{table}{xcolor}
\documentclass[11pt,letterpaper]{applemlr}
\usepackage{amsmath,amssymb}
\usepackage{float}
\usepackage{fontawesome5}
\newcommand{\reportauthornames}{KNOWIN AI}

\newcommand{\reportauthors}{\begingroup
  \setlength{\parskip}{0pt}
  \centering\rmfamily\bfseries\color{titleink}
  \fontsize{14}{17}\selectfont KNOWIN AI\par
  \endgroup
}

\newcommand{\reportcredits}{\begingroup
  \raggedright
  \section*{Authors}
  Names are listed alphabetically by given name within each role.

  \paragraph{Core Contributor.}
  Chenxu~Wang,
  Chunyang~Zhang,
  Haojian~Huang,
  Yehang~Zhang.

  \paragraph{Contributor.}
  Binghui~Xie,
  Bohan~Zhou,
  Chenxu~Wang,
  Chunchun~Yang,
  Chunyang~Zhang,
  Dan~Qiao,
  Han~Yang,
  Haojian~Huang,
  Haozhi~Wang,
  Kaiwen~Zhou,
  Leyi~Wu,
  Peiran~Dong,
  Ruize~Gao,
  Shiyuan~Deng,
  Tianyi~Zhang,
  Wenqian~Li,
  Yangkai~Wei,
  Yehang~Zhang,
  Yinchuan~Li,
  Yingjie~Xu,
  Zexi~Li,
  Zhenqiu~Zhou.

  \paragraph{Project Lead.}
  Yinchuan~Li,
  Zexi~Li.
  \par\endgroup
}

\definecolor{titleink}{HTML}{243E4B}
\definecolor{reportblue}{HTML}{2369A8}
\newcommand{\reportmethod}{KnowinAgent-for-RoboDojo}
\newcommand{\reporttitle}{KARD: A Systematic Design of Robot-Use Agents for Complex Bimanual Manipulation Tasks}
\newcommand{\reportedition}{KnowinAgent-for-RoboDojo Technical Report}
\newcommand{\rsi}{\mbox{KARD-RSI}}
\newcommand{\uni}{\mbox{KARD-Uni}}
\newcommand{\lite}{\mbox{KARD-Uni Lite}}
\newcommand{\rsirepo}{https://github.com/Robo-Harness/KnowinAgent-for-RoboDojo/tree/af49ca43ab0693b39c0e6d2a377501b45bf06aa0}
\newcommand{\unirepo}{https://github.com/Robo-Harness/KnowinAgent-for-RoboDojo-xpolicy-pr/blob/043204577d3a195950a2d31b141d2fe6d66f7f23/policy/KnowinAgent}
\newcommand{\literepo}{https://github.com/Robo-Harness/KnowinAgent-for-RoboDojo/blob/5255884fcea780e965856141266b4bf87883a1a0/policy/KnowinAgent}
\newcommand{\board}{https://robodojo-benchmark.com/leaderboard}
\hypersetup{pdftitle={\reporttitle},pdfsubject={\reportedition},pdfauthor={\reportauthornames},linkcolor=reportblue,citecolor=reportblue,urlcolor=reportblue}
\titleformat*{\section}{\rmfamily\Large\bfseries}
\titleformat*{\subsection}{\rmfamily\large\bfseries}
\titleformat*{\subsubsection}{\rmfamily\normalsize\bfseries}
\titleformat*{\paragraph}{\rmfamily\bfseries}
\DeclareCaptionFormat{custom}{{\bfseries#1 #2} #3}
\titlespacing*{\section}{0pt}{3ex plus .5ex minus .3ex}{1.2ex}
\titlespacing*{\subsection}{0pt}{2.3ex plus .4ex minus .2ex}{.9ex}
\titlespacing*{\subsubsection}{0pt}{1.8ex plus .3ex minus .2ex}{.7ex}
\newcommand{\reportabstract}{We present \textbf{\reportmethod{} (KARD)}, an open-source, general-purpose robot-use agent framework built on the \mbox{KnowinAgent} technology stack for complex bimanual tasks that require precise coordination. In KARD, a vision-language model measures 3D targets from calibrated RGB views and writes Python programs to coordinate both arms and check the outcome of each motion without updating model weights. \rsi{} learns reusable task skills and outcome checks through scored practice and cross-run review. Under the revised rules, which withhold prepared task skills and the simulator's step limit, \uni{} plans within each episode. Applying Knowin's One-Shot Teaching principle, it uses official RGB previews when available to infer task stages and estimate a step budget, scoring 93.78/100 in 138 local episodes. We submitted its lower-cost configuration, \lite{}, for the 1,700-episode official evaluation on the RoboDojo Agent Track in Separate mode, where it achieved the highest average success rate (83.69\%) and placed second in mean score at 85.45/100 (as of 22~December~2026). Beyond RoboDojo, \rsi{} reached 95.0\% success on ten RoboTwin~2.0 tasks and corrected grasp slip and tube alignment on a physical dual-arm robot.}

\renewcommand{\mymaketitle}{\begingroup
  \setlength{\parskip}{3pt}
  \thispagestyle{plain}
  \noindent\hfill\includegraphics[width=1.3in]{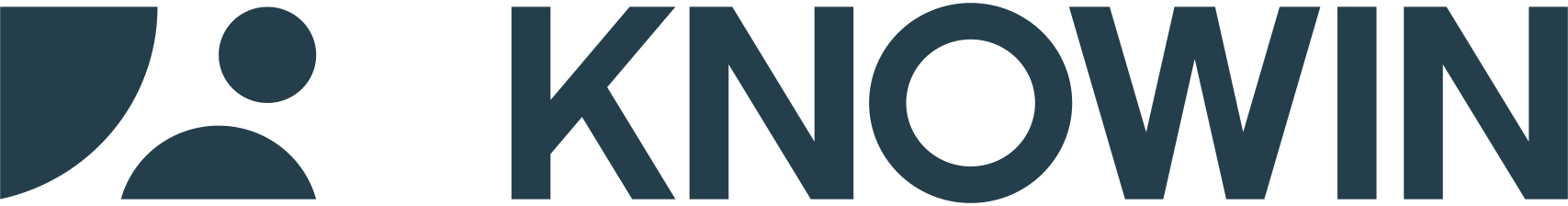}\par
  \vspace{4pt}
  {\color{titleink!20}\hrule height .4pt}
  \vspace{6pt}
  {\centering
    \setlength{\parskip}{0pt}
    {\rmfamily\bfseries\color{titleink}\fontsize{20.3}{23.5}\selectfont
     KARD: A Systematic Design of Robot-Use Agents\\
     for Complex Bimanual Manipulation Tasks\par}
    \vspace{5pt}
    {\rmfamily\color{titleink}\fontsize{12}{14}\selectfont\bfseries\reportedition\par}
  }
  \vspace{12pt}
  \reportauthors
  \vspace{8pt}
    {\centering\rmfamily\fontsize{10.5}{13}\selectfont
      \textbf{Code}\enspace\href{https://github.com/Robo-Harness/KnowinAgent-for-RoboDojo}{\faGithub}
      \qquad
      \textbf{Project Page}\enspace\href{https://robo-harness.github.io/KnowinAgent-for-RoboDojo/}{\faGlobe}
      \qquad
      \textbf{Blog}\enspace\href{https://knowinai.com/tech.html}{\faNewspaper}\par}
  \vspace{10pt}
  {\centering
    \setlength{\parskip}{0pt}
    \captionsetup{font=small,skip=2pt,width=.88\linewidth}
    \includegraphics[width=.88\linewidth,trim=0 38bp 0 0,clip]{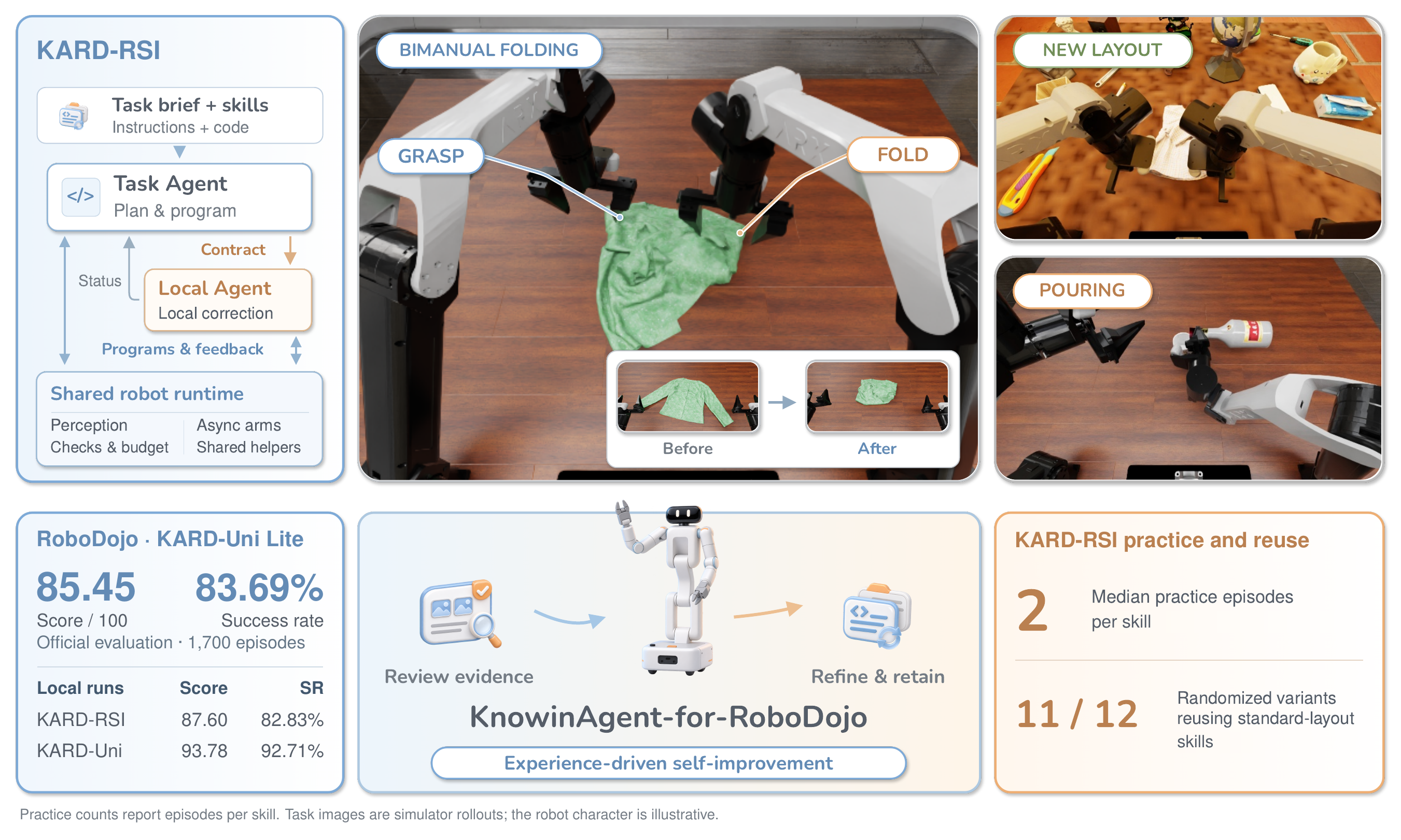}\par
    \captionof{figure}{\textbf{KARD for bimanual manipulation.} The lower left shows the official \lite{} result above two local runs under different protocols. The architecture, manipulation examples, and skill reuse statistics illustrate \rsi{}.}\label{fig:teaser}
  }
  \vspace{8pt}
  \noindent\hfill\begin{minipage}{.88\linewidth}
    \setlength{\parskip}{0pt}
    \linespread{1}\fontsize{11}{14}\selectfont
    {\centering\bfseries Abstract\par}
    \vspace{4pt}
    \noindent\reportabstract\par
  \end{minipage}\hfill\mbox{}\par
  \vfill
  \clearpage
  \endgroup
}

\begin{document}
\newgeometry{left=.92in,right=.92in,top=.60in,bottom=.90in}
\maketitle
\restoregeometry
\begingroup
\setlength{\parskip}{0pt}
\noindent\includegraphics[width=\linewidth,viewport=27 201 1116 460,clip]{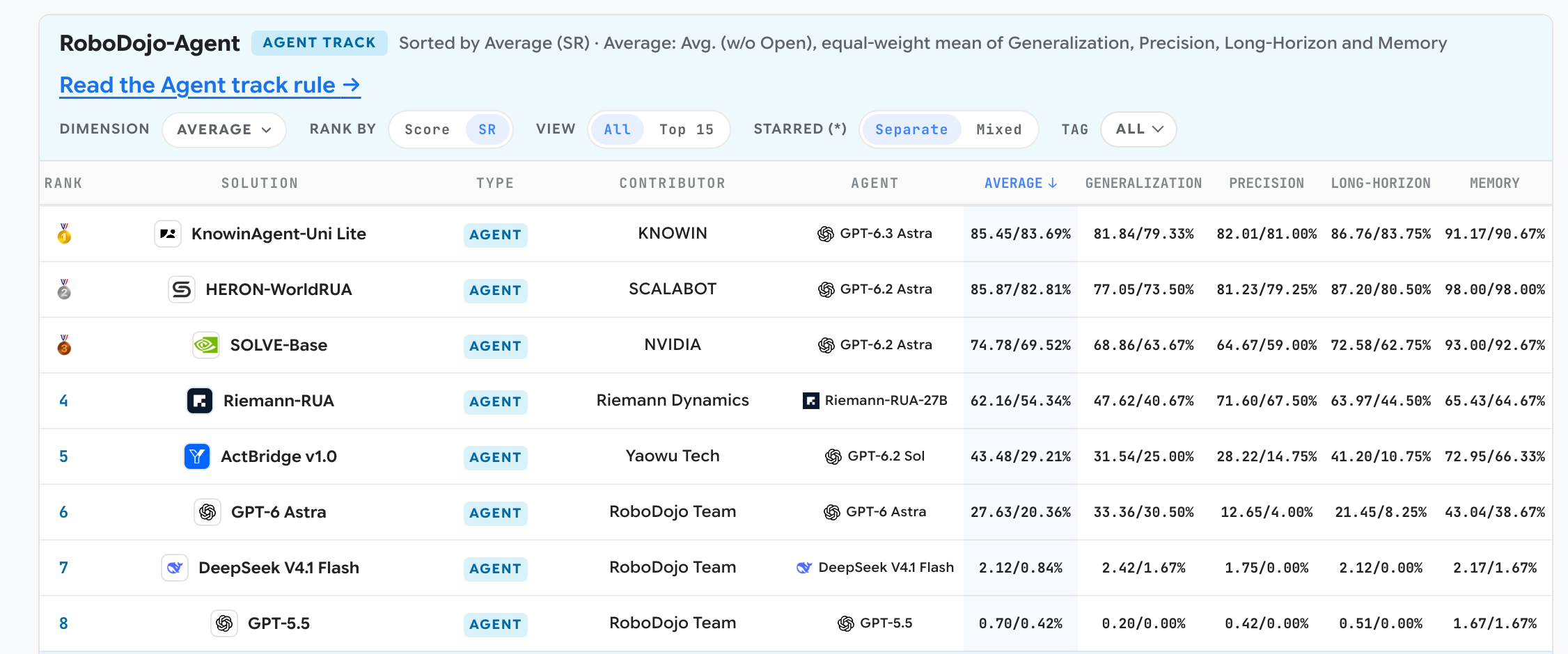}\par
\vspace{6pt}
\noindent\resizebox{!}{.1309\linewidth}{\includegraphics[viewport=0 598 839 1057,clip]{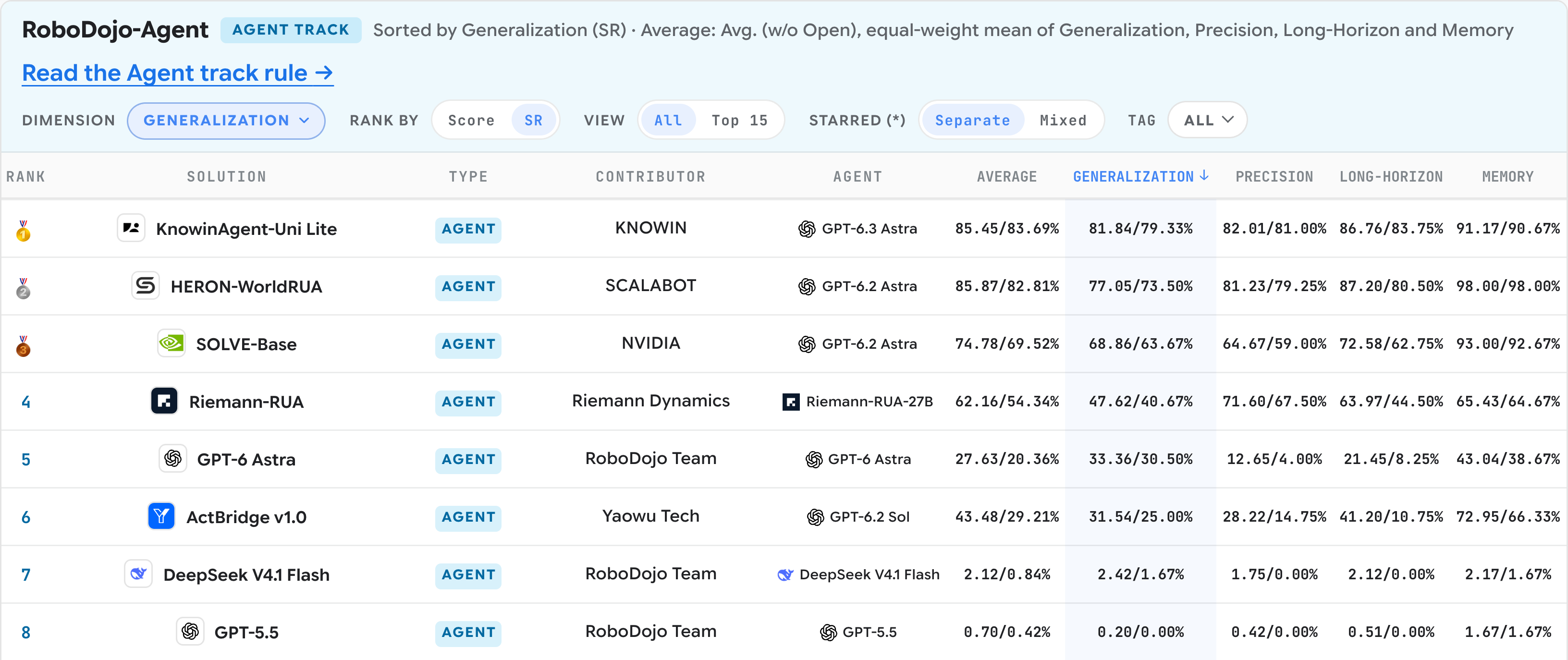}\includegraphics[viewport=2216 598 2532 1057,clip]{figures/leaderboard/generalization.png}}\hfill
\resizebox{!}{.1309\linewidth}{\includegraphics[viewport=0 598 848 1057,clip]{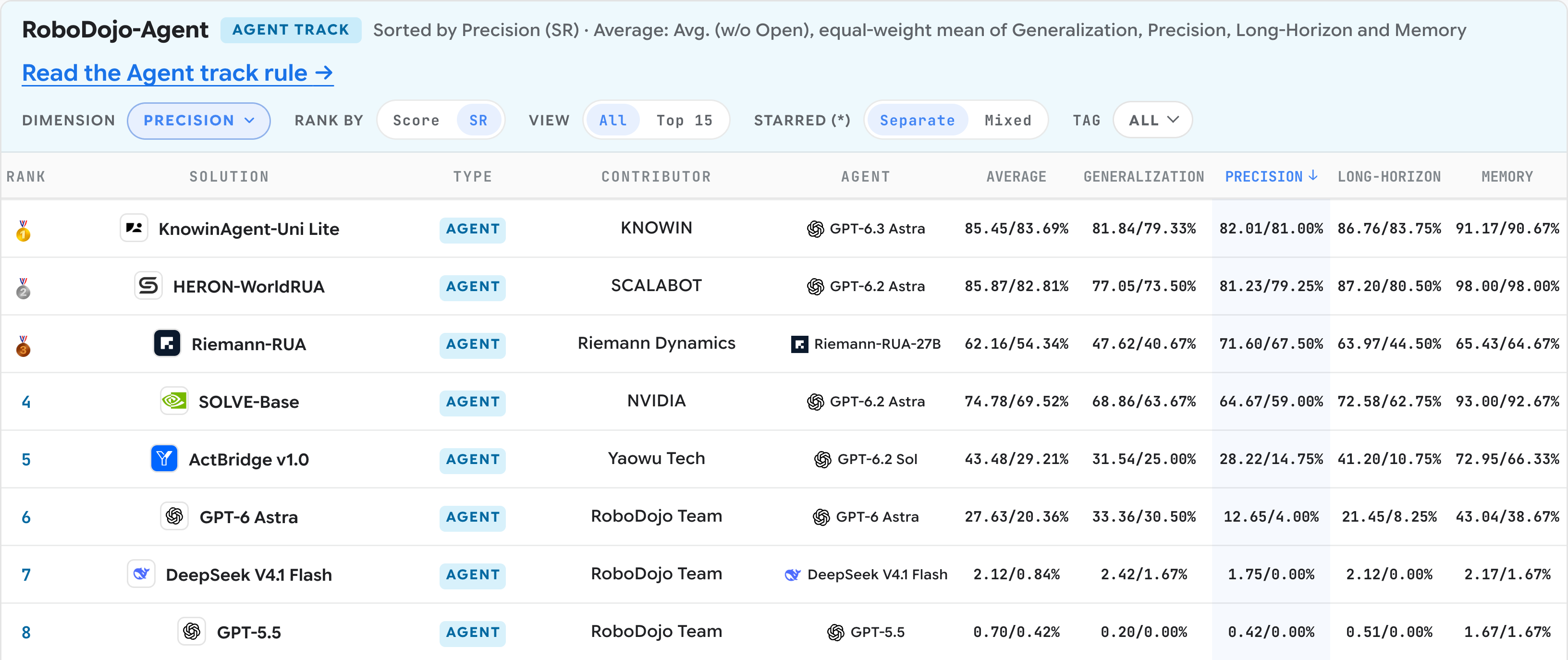}\includegraphics[viewport=2522 598 2769 1057,clip]{figures/leaderboard/precision.png}}\hfill
\resizebox{!}{.1309\linewidth}{\includegraphics[viewport=0 598 839 1057,clip]{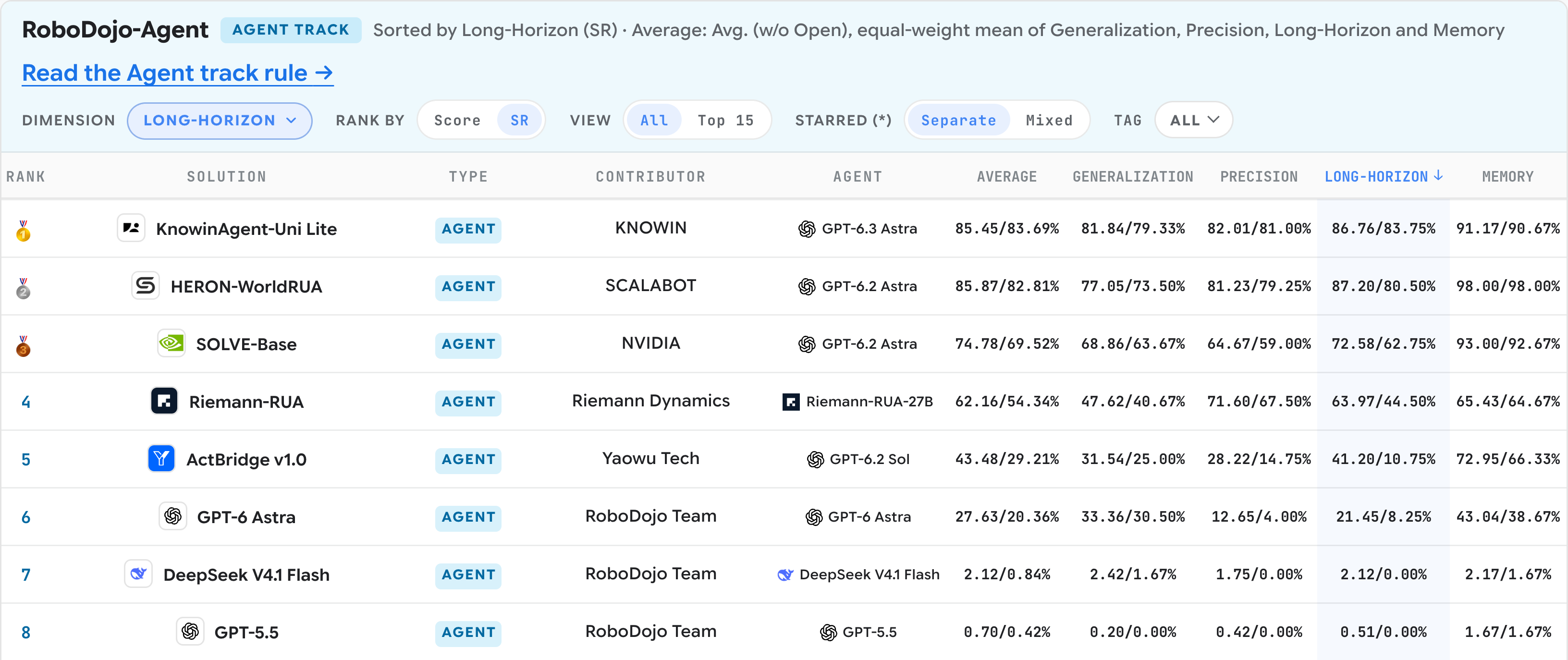}\includegraphics[viewport=2741 598 3018 1057,clip]{figures/leaderboard/long-horizon.png}}\par
\vspace{5pt}
{\small\noindent\textbf{\href{\board}{RoboDojo Agent Track}, 22 December 2026.}
\textbf{KnowinAgent-Uni Lite} (\lite{}) achieved the highest average success rate (83.69\%) in Separate mode. It also led in Generalization (79.33\%), Precision (81.00\%), and Long-Horizon (83.75\%). The screenshots show the top three entries by SR, with each cell reporting score / SR. The lower panels omit other columns.\par}
\endgroup

\section{Introduction}\label{sec:intro}

Suppose someone shows a robot how to fold a shirt. The next shirt is smaller, lies at an angle, and has a sleeve tucked against a wooden stick. We would expect the robot to follow the same folding order without asking for a second demonstration. Which part of the lesson should carry over, and what must the robot work out for itself?

This is the motivation behind Knowin's \href{https://knowinai.com/tech.html}{\textbf{One-Shot Teaching}}. A demonstration can show which parts of an object matter, how the two hands share the work, and what the finished task should look like. The robot must find those parts in the new scene, decide how to reach them, and check what happens when it moves. For instance, it can learn that the two corners of the hem should rise together. It still has to establish that both grippers hold the cloth.

A gripper can report zero width both when it holds thin fabric and when it closes on air. Opening it to try again could release a good grasp. A short lift lets the robot see whether the cloth follows the fingers. Robot-use agents (RUAs)~\citep{via,showharness,agp,openrua,roboharness} use vision-language models (VLMs) to write programs that combine perception and motion~\citep{codeaspolicies,progprompt} and respond to feedback~\citep{innermonologue,pyrualean,hexashell}. An agent can thus devise a grasp test without training a visuomotor policy for each task~\citep{rt2,openvla,pi05}.

We designed \textbf{\reportmethod{} (KARD)} as an open-source showcase of the KnowinAgent technology stack (Figure~\ref{fig:teaser}). Drawing on research into reusable skills~\citep{voyager,wang2026pyruarealrobotexplorationadaptive} and reflection~\citep{reflexion,expel,embodiedevo}, we separate the task procedure from the measurements needed to execute it. The folding procedure specifies when to test a grasp and what to look for. For each shirt, the agent selects a clear view~\citep{bajcsy1988active,observe_then_act,zhang2026worldactionagentharnessing} and measures the grasp points and angles~\citep{tong2024eyeswideshut,spatialvlm,sdvlm}.

We use \mbox{RoboDojo}~\citep{robodojo}, a benchmark for bimanual manipulation, to test whether a procedure still works when the layout changes. The smaller, rotated shirt in our opening example comes from a randomized Generalization trial (Figure~\ref{fig:skill-transfer}). \rsi{} recomputed the grasp pose. When the gripper reported zero width, the agent ran the same lift test. The cuff rose with the gripper, so the robot folded the sleeve.

\paragraph{Where did the lift test come from?}
In the \href{https://arxiv.org/abs/2612.01893v1}{first edition}, \href{\rsirepo}{\rsi{}} discovered the test during scored practice. Cross-run review kept it in a frozen task skill (Section~\ref{sec:method}). Editing a skill offered an alternative to updating model weights~\citep{r2si} or training a policy on demonstrations~\citep{diffusionpolicy,fang2026worldincontextlearningagentic}.

RoboDojo's \href{https://robodojo-benchmark.com/leaderboard/agent-rule}{14 November 2026 Agent Track update} ruled out prepared task skills and refinement from RoboDojo rollouts. How could a robot decide what to check on its first attempt? We designed \href{\unirepo/docs/development.md}{\uni{}} to use a single set of tools across tasks and build a plan within each episode. From an official RGB preview, the agent can see the cuff rise, infer a check to run on the new shirt, and use the clip length to estimate a step budget (Section~\ref{sec:uni}).

This problem extends beyond RoboDojo. A user can demonstrate a preferred fold once. The robot still has to choose where to grasp each new shirt and decide whether to try again if a sleeve slips.

The organizers evaluated our lower-cost configuration, \href{\literepo/README.md}{\lite{}}, on 34 tasks. It earned full credit on 1,407 of 1,700 episodes and led the Agent Track by average success rate in Separate mode. Section~\ref{sec:official} reports the official results and our separate local evaluation of \uni{}. We then study transfer on RoboDojo and RoboTwin~2.0~\citep{robotwin2} with \rsi{} (Section~\ref{sec:results}), compare individual tasks (Section~\ref{sec:task_cases}), and examine how a physical robot recovers from missed grasps and tool slip (Section~\ref{sec:realworld}).

\FloatBarrier
\section{KARD-RSI: An Evolvable Harness for Bimanual Manipulation}\label{sec:method}

In the folding example, the first shirt measured $60\times28$\,cm and lay at $10^\circ$ to the table axis during practice. The test shirt measured $48\times25$\,cm and lay at $-4^\circ$ amid clutter (Figures~\ref{fig:skill-evolution} and~\ref{fig:skill-transfer}). The cuffs had moved. The test for a good grasp still worked. This distinction guides what \rsi{} saves from practice.

\subsection{System Overview}\label{sec:system}

\begin{figure}[t]
  \centering
  \includegraphics[width=\linewidth]{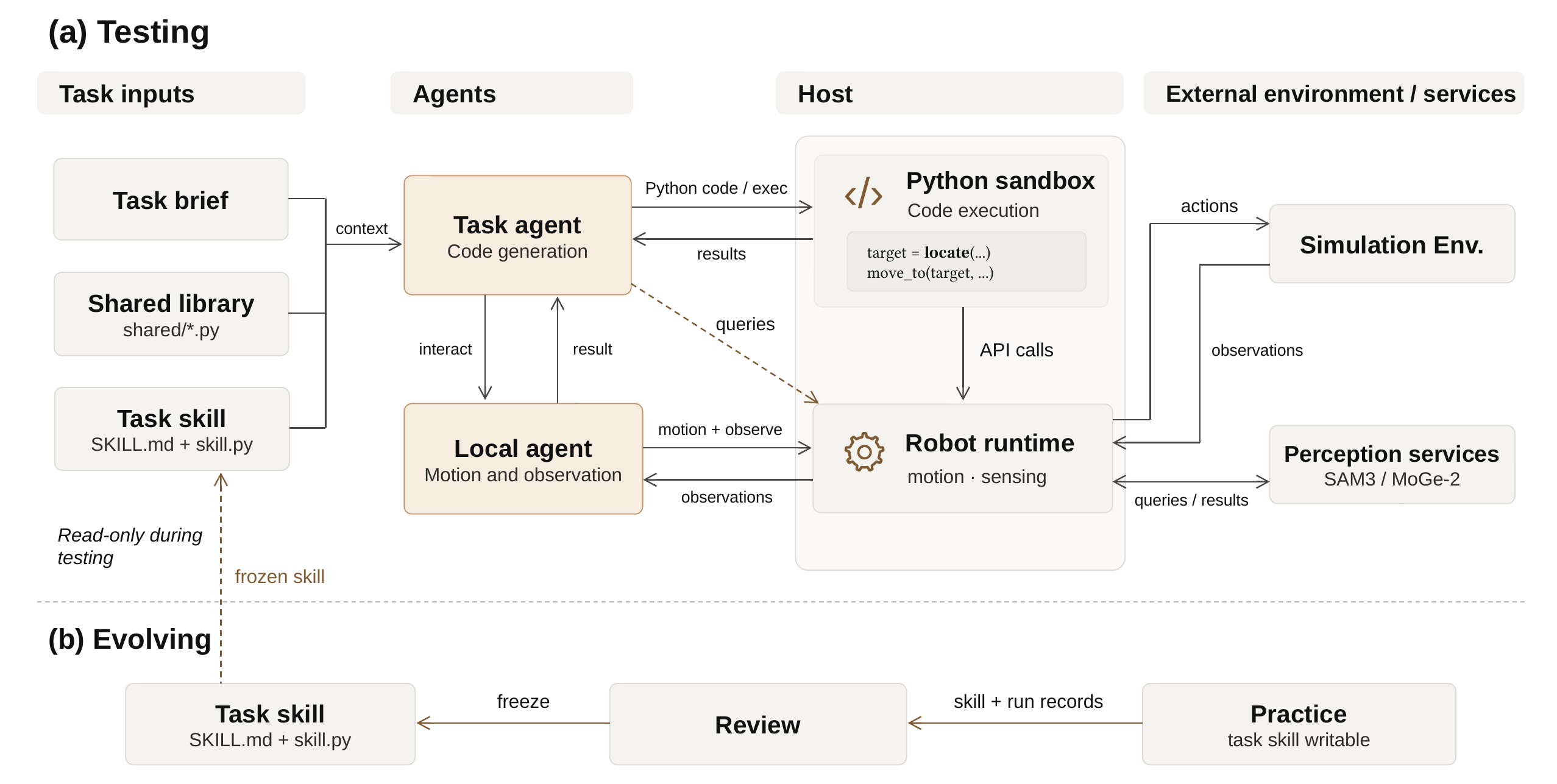}
  \caption{\textbf{KARD-RSI system architecture.} (a)~Testing: the task agent reads the task brief, shared library, and frozen task skill, then submits Python programs to a sandboxed robot runtime or delegates fine contact alignment to a local agent with explicit step and motion limits. (b)~Evolving: the agent edits the task skill during scored practice, and cross-run review merges run records and removes scene-specific parameters before freezing the skill for testing.}
  \label{fig:system}
\end{figure}

The \href{https://knowinai.com/tech.html}{KnowinAgent} harness keeps the task goal, current observations, tools, and outcomes of earlier actions available to the model. The same instruction can therefore lead to different motions. A sleeve lying flat calls for a grasp. A sleeve already held by the other arm may call for a better camera view.

In \rsi{}, the coding VLM and shared library stay fixed. The agent edits a task skill during scored practice without demonstrations or weight updates. Four principles guide its design.

\begin{itemize}
  \item \textbf{Programmatic.} A program pairs each motion with a check. If a sleeve stays on the table when the wrist rises, the program stops before carrying the empty gripper across the shirt (Section~\ref{sec:control}).
  \item \textbf{Evolvable.} The agent edits skills during practice. Cross-run review retains stage logic and verification checks for new layouts (Section~\ref{sec:learning}).
  \item \textbf{Grounded.} The agent chooses what to measure and where to look. Geometric tools recover 3D targets from calibrated RGB images (Section~\ref{sec:perception}).
  \item \textbf{Budgeted.} The agent decides whether another attempt leaves time to finish the task and bring both arms home (Section~\ref{sec:budgets}).
\end{itemize}

\paragraph{What the agent reads and writes.}
At test time the task agent receives three read-only inputs (Figure~\ref{fig:system}a). The task brief describes the goal. The shared library (\texttt{shared/*.py}) provides cross-task tools. The frozen task skill pairs a written procedure (\texttt{SKILL.md}) with Python helpers (\texttt{skill.py}). A temporary workspace holds the current plan, measurements, and notes. The host discards it after the episode.

\paragraph{Execution architecture.}
To lift a hem, the task agent submits a short program to the Python sandbox. The robot runtime calls SAM~3~\citep{sam3} and MoGe-2~\citep{moge2} to locate the fabric, checks which arm can reach each corner, and queues the two grasps. It returns the poses reached, tracking errors, images, outcomes of physical checks, and remaining resource budgets.

The measured poses tell the agent how far each hand traveled. The wrist images tell it whether the fabric followed. With this feedback the task agent can continue, inspect one corner more closely, or try a different grasp. For fine alignment, it can delegate a sequence of small corrective moves to a local agent with explicit step and motion limits.

\paragraph{Practice, review, and testing.}
The difference between practice and testing lies in what survives a reset (Figure~\ref{fig:system}b). During scored practice the task agent may revise instructions and helper functions as it works. Review compares the resulting code and execution records across runs. It keeps the order of operations, visual checks, and recovery procedures, and removes the coordinates and angles specific to each scene. We freeze the reviewed skill before testing on unseen layouts. The agent has no access to live scores or resets during a test episode.

\subsection{Programmatic Bimanual Control and Local Interaction}\label{sec:control}

The same arm can serve as a manipulator in one stage and an observer in the next. To move a bowl, one arm can carry it while the other brings a wrist camera alongside the rim. To lift a shirt hem, both arms must rise together. Each program tests the measured poses with \texttt{check\_reach} before assigning roles. Per-arm motion queues let compatible commands advance in the same control step. One arm can also hold an object steady for a handover.

\paragraph{Explicit outcome checks.}
A rigid object usually leaves a gap between the fingers. Thin cloth can leave the jaws almost touching even when they hold the fabric securely. In the practice episode in Figure~\ref{fig:skill-evolution}b, \texttt{pick} reported a miss and stopped the transport. The wrist image showed cloth between the fingertips. The agent kept the fingers closed and lifted the wrist by 71\,mm in four actions. Both cameras showed the cuff rising. The agent could now move the sleeve and save this test for later grasps.

This check changes the structure of the program. The agent separates closing the fingers, lifting to test contact, and carrying the sleeve across the shirt. A failed check interrupts the sequence while the hand is still near the intended grasp point. A retry then starts from the current view of the cuff.

\paragraph{Step-limited local alignment.}
A coin held above a narrow slot may need several millimeter-scale adjustments. The task agent specifies the target, each arm's role, the allowed motions, whether the gripper may open, the maximum displacement per step, the total step limit, and a visual condition for completion. Within these limits, the local agent alternates wrist observations and small motions. The local agent returns \texttt{completed} when the condition holds, \texttt{unresolved} when progress stalls or the step limit is reached, and a request to replan if the starting conditions fail.

In Figure~\ref{fig:metric-case}d, the gripper reached the predicted height of the slot, yet both wrist views still showed the lower edge of the coin. The local agent lifted the coin slightly and returned \texttt{unresolved} with 155 actions left. That decision preserved the grasp and gave the task agent time to check the slot height again (Section~\ref{sec:perception}).

\subsection{Skill Self-Evolution Across Episodes}\label{sec:learning}

\begin{figure}[t]
  \centering
  \includegraphics[width=\linewidth]{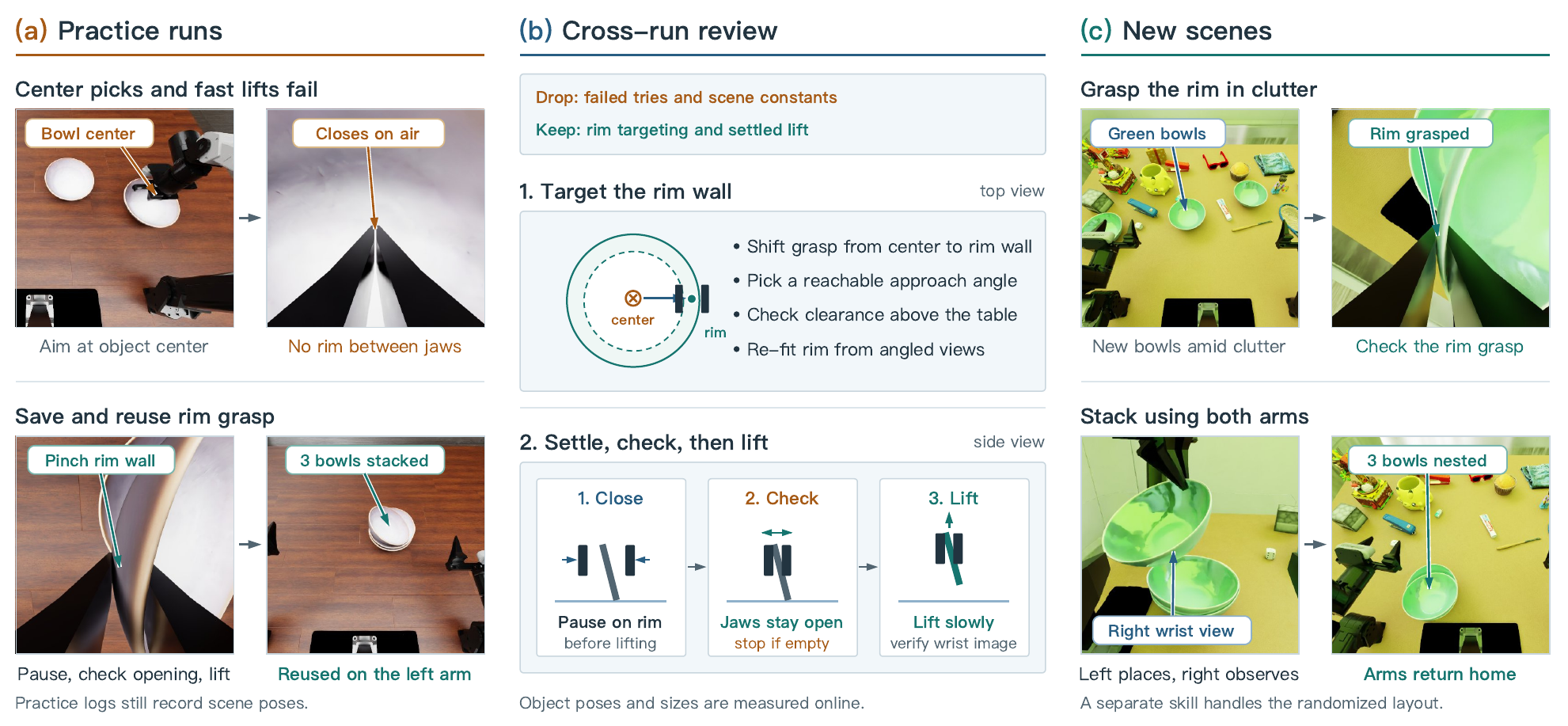}
  \caption{\textbf{Learning to grasp a bowl by the rim.} (a)~A center grasp closes on empty space. A second grasp slips off the sloped wall. The agent writes a helper that lets the fingers settle before lifting, then uses it on the other arm. (b)~Review keeps the rim geometry, table clearance, angled-view check, and lift sequence. The robot measures each new bowl at test time. (c)~A separate frozen skill handles clutter. The left arm carries the bowl while the right wrist checks the grasp from the side.}
  \label{fig:skill-main}
\end{figure}

A correction that works on one object may help with the next. In bowl stacking, a center grasp closes on air. In our trial, the first rim grasp slipped because the fingers lifted before settling against the sloped wall. Figure~\ref{fig:skill-main} shows how \rsi{} turned two failed attempts into a procedure another arm could use.

\suppressfloats[t]

\paragraph{In-episode skill editing.}
After a center grasp closed on air and a rim grasp slipped, the agent wrote \texttt{settled\_rim\_pick}. The helper closes the gripper in place, checks that a gap remains, and only then lifts gently. The runtime reloads edited modules before each program turn. In the same episode, the agent called the new helper on the next bowl with the opposite arm. The same editing mechanism let it turn the cuff test into \texttt{cloth\_grasp\_stage} before lifting the hem (Appendix~\ref{sec:case-learning}).

\paragraph{Cross-run skill review.}
The reviewed bowl skill uses \texttt{bowl\_rim\_geometry} to find a reachable wall with clearance above the table. It passes the measured grasp pose to \texttt{settled\_rim\_pick}. Review retains the relation between the rim and the fingers and removes the practice bowl's pose, size, and grasp angle. The cluttered bowl layout uses a separate skill to find the rim around obstacles. Bowl stacking was the exception among the twelve paired tasks (Table~\ref{tab:reuse}).

Review of the two cloth-folding runs produced a different outcome. The frozen skill retained the five stages of the fold and separate helpers for testing a grasp, lifting the hem, and recovering a stalled arm (Figure~\ref{fig:skill-content}). For the smaller checkered shirt, this skill sufficed. When the left arm stalled above the hem, the agent moved the opposite wrist clear, measured the corner again, and called the same helper with the new coordinates. It completed the fold and returned home in 270 actions (Figure~\ref{fig:skill-transfer}).

\FloatBarrier
\subsection{Active and Metric Perception}\label{sec:perception}

\begin{figure}[t]
  \centering
  \includegraphics[width=\linewidth]{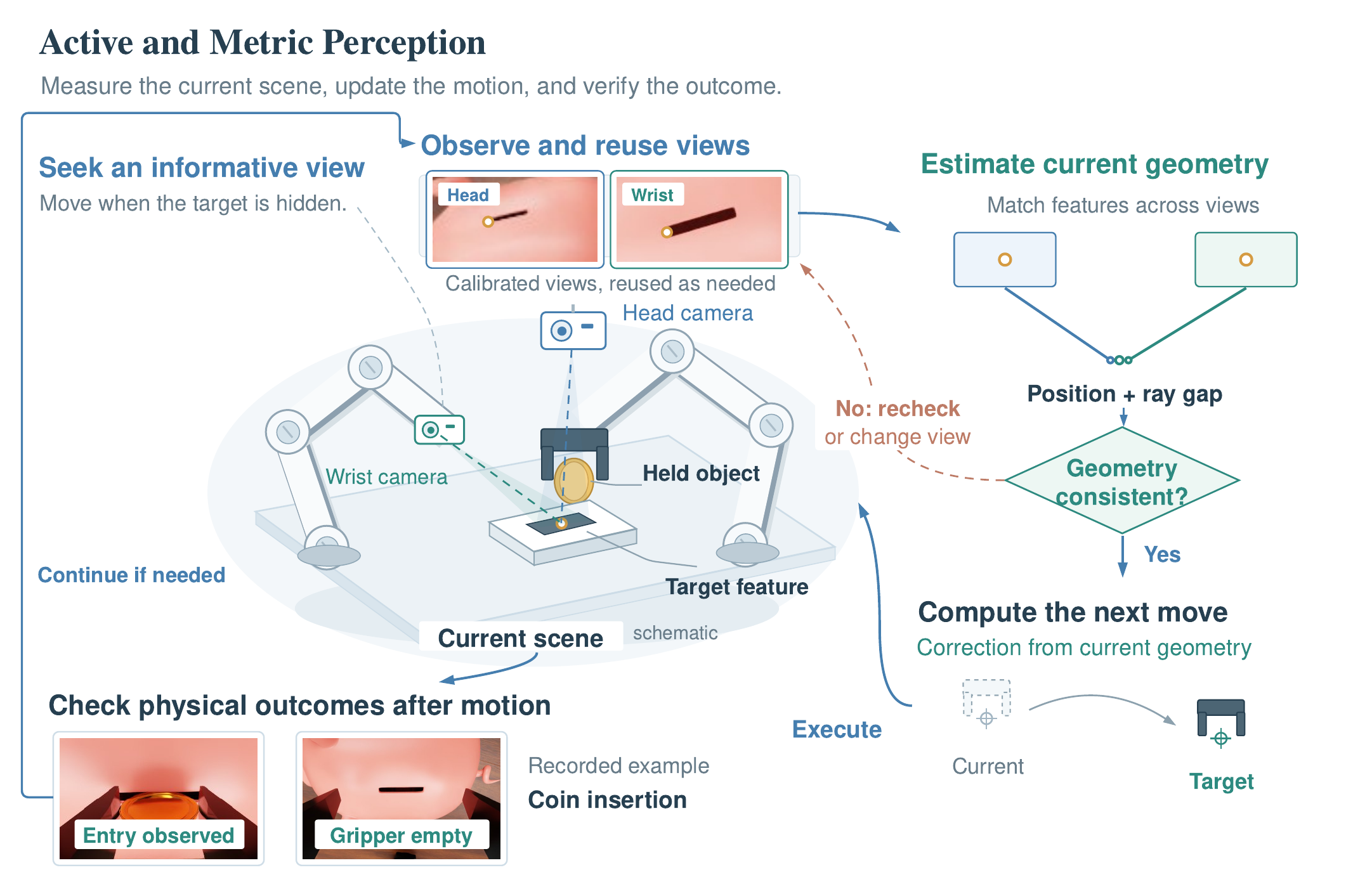}
  \caption{\textbf{Active and metric perception.} The agent acquires or reuses calibrated views, checks 3D geometry, and verifies outcomes after motion. Blue arrows show the main flow; the dashed orange branch indicates remeasurement or a new view. Insets show a recorded coin-insertion episode; the robot scene is schematic.}
  \label{fig:perception}
\end{figure}

Review removes scene coordinates. At test time, an arm can hide the target just as the agent needs to measure it. \rsi{} stores calibrated RGB images and arm poses in a frame cache so the agent can revisit an earlier view of a stationary target (Figure~\ref{fig:perception}).

\suppressfloats[t]

\paragraph{Active wrist views and frame caching.}\label{sec:active}
In Figure~\ref{fig:active-views}, the head camera could not resolve the balls inside the cup. The agent moved one wrist above the cup and the other above the vase. It counted seven balls and fitted the cup rim in the first view. In the second, an initial mask selected the floor of the vase. The striped lip revealed the actual opening and the clearance needed to pour. The measurements reused both cached views at no further motion cost.

\paragraph{3D geometry and error checks.}
The VLM chooses the contact feature. For a whole object or surface, the runtime combines open-vocabulary segmentation~\citep{sam3} with monocular 3D estimation~\citep{moge2} and scales the depth against a visible support plane. For a thin edge or slot, the agent can mark the same point in two views. The runtime triangulates the viewing rays and rejects inconsistent measurements using the ray gap or surface-fit error. A new view after motion lets the agent check the outcome.

\paragraph{Returning to the stalled insertion.}
To resume the coin insertion from Section~\ref{sec:control}, the task agent triangulated the slot endpoints from two views saved before pickup. Both heights agreed within 0.4\,mm and placed the slot 11\,mm below the initial estimate. The coin had moved. In the current views the rays for its lower edge missed by 6\,mm, twice the allowed gap. Fitting a disk around the triangulated center placed the edge 6.5\,mm above the slot and 4.7\,mm off center. The local agent corrected the offset, lowered the coin in 1--2\,mm steps, and released it when the rim covered its lower edge (Figure~\ref{fig:metric-case}f--i).

\FloatBarrier
\subsection{Budget-Aware Execution}\label{sec:budgets}

A new wrist view or a second grasp costs steps that both arms may need to return home. In one folding episode, \rsi{} spent 137 of 500 steps trying to clear a stick from the right sleeve's path (Figure~\ref{fig:budget-pair}b). Could it afford another attempt?

\paragraph{Home-return step checks.}
The task agent assigns steps to each stage and holds a safety reserve $c_{\mathrm{reserve}}$. Each turn reports elapsed time, turns used, and remaining steps $b_{\mathrm{remaining}}$. Before a non-final move, the runtime estimates the motion cost $c_{\mathrm{move}}$ and home-return cost $c_{\mathrm{return}}$ from the proposed poses. It blocks the move if $c_{\mathrm{move}}+c_{\mathrm{return}}+c_{\mathrm{reserve}}>b_{\mathrm{remaining}}$.

\paragraph{Zero-step queries.}
Checking reachability or measuring a cached view costs no simulator steps. Up to two consecutive read-only queries are exempt from the program limit (Appendix~\ref{sec:supp-specs}). Appending each turn preserves the prompt prefix for cache reuse.

\paragraph{Stage replanning.}
The agent had allowed 50 steps for cleanup. Of the 363 steps left, it had budgeted 311 for folding and returning home. It left the stick in place, shifted the right grasp about 25\,mm inward, and folded the sleeve inside the shirt outline. Both arms returned home at action 440 with full credit. Without budget planning, the last correction left only 27 actions, too few to return (Appendix~\ref{sec:case-budgets}).

To decide when to leave the stick in place, \rsi{} used the frozen task skill to identify the remaining stages and the simulator's step limit to calculate how many steps it had left.

\clearpage
\section{From KARD-RSI to KARD-Uni}\label{sec:uni}

Under the \href{https://robodojo-benchmark.com/leaderboard/agent-rule}{revised Agent Track rules}, the agent cannot preload task skills or refine them from RoboDojo rollouts. It also cannot read the simulator's step limit. We therefore designed \uni{} to plan the stages and budget its steps within each episode. It retains \rsi{}'s programmatic control and active perception and uses the same prompts and tools across tasks (Table~\ref{tab:versions}).

\begin{table}[H]
\centering\small\setlength{\tabcolsep}{4pt}\renewcommand{\arraystretch}{1.12}
\caption{\textbf{How KARD-RSI and KARD-Uni execute a task.} Both use RGB views and robot state. Neither receives live scores or simulator depth at test time.}
\label{tab:versions}
\newcolumntype{L}[1]{>{\raggedright\arraybackslash}p{#1}}
\begin{tabular*}{\linewidth}{@{\extracolsep{\fill}}l L{.377\linewidth} L{.385\linewidth}@{}}
\toprule
& \textbf{\rsi{}} & \textbf{\uni{}} \\
\midrule
Task inputs & Task brief and a frozen task skill from scored practice and cross-run review & Official instruction and optional RGB previews, with no prepared skill \\
\addlinespace[3pt]
Skill reuse & Frozen skills transfer across layouts & New helpers last one episode \\
\addlinespace[3pt]
3D geometry & MoGe-2 and two-view triangulation of selected points & Pretrained MoGe-3 (no fine-tuning) and stereo depth scaling \\
\addlinespace[3pt]
Arm control & Per-arm motion queues and a local agent for fine alignment & Synchronized paths and contact routines called by the task agent \\
\addlinespace[3pt]
Step budget & Known limit with home-return step checks before non-final moves & Estimated from preview length when available, for planning only \\
\addlinespace[3pt]
Completion & Check the goal, home poses, and simulator status & Check the final views and return pose, with optional independent visual review \\
\bottomrule
\end{tabular*}
\end{table}

\subsection{One-Shot Teaching from Video}\label{sec:teaching}

A single official RGB preview can show the agent how to fold a shirt and help it estimate how many steps to set aside. Following Knowin's \href{https://knowinai.com/tech.html}{\textbf{One-Shot Teaching}} principle, \uni{} uses the example without updating model weights. Our \href{https://mp.weixin.qq.com/s/YafqQTrzCaNnCrzmByq0Yg}{implementation} accepts multiple clips and falls back to the instruction and live views when none are available.

\paragraph{From video to an episode-local skill.}
The \href{\unirepo/runtime/knowin_agent/perception/demo_video.py}{video tool} samples frames and finds changes near the fingers in wrist views. The agent can compare close-ups before and after a grasp. If the cuff rises with the gripper, the agent can check for the same motion on its own lift. The final frame shows where the sleeve should lie. The agent receives no recorded joint trajectories or simulator states.

For the final fold, the agent can write a Python helper that takes two hem corners and a fold line as inputs, lifts both corners, and pauses for a visual check. It can run the code directly or register it with \texttt{synthesize\_episode\_skill}. The compiler checks the signature and screens for hard-coded 3D positions. The host discards the helper and working memory at the end of the episode.

\paragraph{Budget-aware execution from video.}
Repeated attempts can leave too few steps to finish the fold and return home (Section~\ref{sec:budgets}). Under the revised rules, the simulator's step limit is hidden. To \href{\unirepo/runtime/knowin_agent/runtime/budget.py}{estimate a step budget}, \uni{} takes the median frame count $F$ of the head-camera previews as a baseline. At a control rate of $f$\,Hz, $\hat b=\operatorname{round}(1.2F+4f)$ allows 20\% for retries and four seconds to settle and return home. For example, 500 frames at 25\,Hz yield a budget of 700 steps.

Each tool response reports the margin left after subtracting steps used and, when required, the estimated home-return cost and safety reserve. A small margin can prompt the agent to skip a retry. The estimate guides planning only. It never blocks a move. Without a frame count, the agent receives no estimate.

\subsection{Active and Metric Perception in KARD-Uni}\label{sec:uni_measure}

The video identifies the hem corners, but their coordinates change with each shirt. The agent measures their current 3D positions using SAM~3~\citep{sam3} masks and MoGe-3~\citep{moge3} point maps from the head and wrist cameras. If an arm hides a corner, the opposite wrist can bring it into view. If the cloth shifts, the agent can call the same helper with new measurements.

\paragraph{Depth at the point of contact.}
In \rsi{}, the task agent can select individual points for two-view triangulation. In \uni{}, stereo matches set the metric scale of MoGe-3 depth predictions at inference time. We use the released checkpoint \textbf{without additional training or fine-tuning}. The runtime masks out the robot and matches patches along epipolar lines. It rejects a match if the rays pass more than 4\,mm apart, meet at less than $6^\circ$, or give forward and reverse estimates more than 4\,mm apart. When a wrist view yields too few reliable matches, the runtime can use the calibrated head view or the table plane. If scale remains uncertain, the agent can move the wrist and measure again.

\subsection{Rehearsing a Motion and Checking Its Outcome}\label{sec:uni_motion}

Each arm can reach its corner of the shirt on its own, yet the forearms may collide as they lift together. To anticipate such conflicts, \uni{} uses design principles and a subset of the technologies behind \href{https://knowinai.com/tech.html}{\textbf{KnowinWorld}}, a core component of Knowin's GLOW framework. We apply them to trajectory rehearsal, using inverse kinematics to check reachability and geometric tests to verify clearance between the arms.

\paragraph{Before motion.}
The agent can overlay a proposed grasp on camera views. The \href{\unirepo/runtime/knowin_agent/program/sdk/kinematics_ops.py}{route checker} tests the approach, lift, and transfer without moving the robot. It compares wrist angles and flags obstacles. For a two-arm lift, the planner synchronizes both paths and checks clearance at each step. The agent can revise the approach before the forearms collide.

\paragraph{After contact.}
A clear path for both wrists does not guarantee that the cloth will rise. If the fingers close almost completely near the table, the runtime flags an uncertain grasp. The agent can lift slightly and inspect both corners before folding.

For fine alignment, \rsi{} can delegate control to a local agent. In \uni{}, the task agent calls general contact routines directly. In key insertion, a \href{\unirepo/runtime/knowin_agent/program/sdk/motion_ops.py}{routine} can withdraw and try small lateral offsets after meeting resistance. The task agent checks whether the key entered the slot or slipped between the fingers. When a preview is available, the estimated margin (Section~\ref{sec:teaching}) helps the agent decide whether to try again.

\paragraph{Checking completion.}
The prompt asks the agent to wait five steps for the scene to settle and inspect the final views. When required, the host checks that both arms are home and the grippers are open. A visual critic can review the result up to twice per episode using the same model in a fresh context. It can suggest a correction. Only the task agent controls the arms.

\paragraph{Official deployment.}
We developed the \href{\unirepo/docs/development.md}{shared tools} in our simulator and on RoboTwin~2.0, then froze them for evaluation. Image caching constraints and API availability led us to deploy a lower-cost configuration, \lite{}. The service capped requests at 50 images. The \href{\literepo/services/omni_imgwin_gw.py}{gateway} forwards up to 48 images unchanged by default. Above that threshold it preserves the first six images and replaces older intermediate images in batches of 24 with text markers. A request with 50 images retains the first six and last 20. We did not measure its effect on cost or performance separately.

\clearpage
\section{KARD-Uni Results on the RoboDojo Agent Track}\label{sec:official}

\subsection{Official Evaluation of KARD-Uni Lite}

The organizers evaluated \lite{} as \textbf{KnowinAgent-Uni Lite} on 34 tasks with 50 episodes each. As of 22 December 2026, it achieved the highest average success rate (\textbf{83.69\%}) and placed second in mean score (\textbf{85.45/100}) in Separate mode (Table~\ref{tab:official}). The evaluation used seed~3 and covered Generalization (12 tasks), Precision (8), Long-Horizon (8), and Memory (6). Each Generalization task had 25 standard and 25 randomized layouts.

A successful episode earns 100 points. We average scores and success rates within each task, across tasks within each dimension, then equally across the four dimensions. Pooling the 1,407 successes over 1,700 episodes gives 82.76\%, which weights dimensions by their number of tasks.

\begin{table}[H]
\centering\footnotesize\setlength{\tabcolsep}{2.5pt}\renewcommand{\arraystretch}{1.13}
\caption{\textbf{Official \href{\board}{RoboDojo Agent Track} in Separate mode, 22 December 2026.} Entries are sorted by average success rate. Each cell reports mean score / SR (\%). Bold marks the highest value for each metric.}
\label{tab:official}
\newcommand{\sr}[2]{#1\,/\,#2}
\begin{tabular*}{\linewidth}{@{\extracolsep{\fill}}lccccc@{}}
\toprule
Entry & Generalization & Precision & Long-Horizon & Memory & Average\\
\midrule
\textbf{KnowinAgent-Uni Lite} & \sr{\textbf{81.84}}{\textbf{79.33}} & \sr{\textbf{82.01}}{\textbf{81.00}} & \sr{86.76}{\textbf{83.75}} & \sr{91.17}{90.67} & \sr{85.45}{\textbf{83.69}} \\
HERON-WorldRUA & \sr{77.05}{73.50} & \sr{81.23}{79.25} & \sr{\textbf{87.20}}{80.50} & \sr{\textbf{98.00}}{\textbf{98.00}} & \sr{\textbf{85.87}}{82.81} \\
SOLVE-Base & \sr{68.86}{63.67} & \sr{64.67}{59.00} & \sr{72.58}{62.75} & \sr{93.00}{92.67} & \sr{74.78}{69.52} \\
Riemann-RUA & \sr{47.62}{40.67} & \sr{71.60}{67.50} & \sr{63.97}{44.50} & \sr{65.43}{64.67} & \sr{62.16}{54.34} \\
ActBridge v1.0 & \sr{31.54}{25.00} & \sr{28.22}{14.75} & \sr{41.20}{10.75} & \sr{72.95}{66.33} & \sr{43.48}{29.21} \\
GPT-6 Astra & \sr{33.36}{30.50} & \sr{12.65}{4.00} & \sr{21.45}{8.25} & \sr{43.04}{38.67} & \sr{27.63}{20.36} \\
DeepSeek V4.1 Flash & \sr{2.42}{1.67} & \sr{1.75}{0.00} & \sr{2.12}{0.00} & \sr{2.17}{1.67} & \sr{2.12}{0.84} \\
GPT-5.5 & \sr{0.20}{0.00} & \sr{0.42}{0.00} & \sr{0.51}{0.00} & \sr{1.67}{1.67} & \sr{0.70}{0.42} \\
\bottomrule
\end{tabular*}
\end{table}

\lite{} led by SR in three dimensions. On Long-Horizon tasks it completed more episodes than HERON-WorldRUA but earned less partial credit. Incomplete episodes contributed 3.01 points to our Long-Horizon score and 6.70 to HERON-WorldRUA's. We used GPT-6.3 Astra and HERON-WorldRUA used GPT-6.2 Astra.

\subsection{Local Evaluation of KARD-Uni}

We also evaluated the frozen \uni{} locally with GPT-6.3 Astra and official RGB previews. Twelve of the 34 tasks have two layout types, giving 46 variants. We sampled one layout per variant from each of banks 0, 1, and 2. \uni{} scored 93.78/100 and earned full credit in 126 of 138 episodes, including all three attempts for 39 variants. The \href{\unirepo/docs/development.md}{local runs} averaged 578 seconds. We used none of them to tune or select the submission.

\begin{table}[H]
\centering\small\setlength{\tabcolsep}{4pt}\renewcommand{\arraystretch}{1.13}
\caption{\textbf{Official and local evaluations under the revised rules.} Score and SR weight the four dimensions equally. The last column counts full-credit episodes. Sampling and deployment conditions differ.}
\label{tab:runs}
\begin{tabular*}{\linewidth}{@{\extracolsep{\fill}}llcrrr@{}}
\toprule
Version & Evaluation & Sampling & Score & SR (\%) & Full credit\\
\midrule
\textbf{\lite{}} & Official & 34 tasks $\times$ 50 & 85.45 & 83.69 & 1,407/1,700\\
\uni{} & Local & 46 variants $\times$ 3 & 93.78 & 92.71 & 126/138\\
\bottomrule
\end{tabular*}
\end{table}

The two evaluations used different layouts and sample sizes (Table~\ref{tab:runs}). Their scores cannot isolate the effect of the Lite configuration. Both runs tested whether one harness could handle all 34 tasks without prepared task skills.

\clearpage
\section{KARD-RSI Results on RoboDojo and RoboTwin 2.0}\label{sec:results}

The original \rsi{} evaluation asked a different question. After scored practice and cross-run review, how well does a frozen task skill transfer to unseen layouts? We report the local results under the earlier protocol, which also included the Open dimension.

\subsection{Experimental Setup}\label{sec:setup}

On \textbf{RoboDojo}~\citep{robodojo}, \rsi{} controls a bimanual ARX-X5 robot in Isaac Sim across 54 task variants (42 base tasks, 12 paired across standard and randomized layouts) spanning five dimensions: \emph{Generalization}, \emph{Precision}, \emph{Long-Horizon}, \emph{Memory}, and \emph{Open}. Our local evaluation uses five released evaluation layouts per variant (270 episodes total). Progress scores (0--100) and full-credit success rates (SR) are averaged within each variant, across variants within each dimension (weighting standard and randomized layouts equally in \emph{Generalization}), and equally across the five dimensions. The \href{https://robodojo-benchmark.com/leaderboard/protocol?lang=en}{official Agent Track} reports a four-dimension average excluding \emph{Open}. On \textbf{RoboTwin~2.0}~\citep{robotwin2}, \rsi{} controls a bimanual AgileX platform in SAPIEN on 10 tasks drawn by stratified random sampling over VLA~\citep{pi05} and coding-agent~\citep{fang2026worldincontextlearningagentic} difficulty levels, matching 50-task benchmark averages within 1.2 percentage points. Each skill is developed without demonstrations over two Clean practice episodes and one review pass, and tested on three Clean and three Randomized unseen seeds (60 episodes total) under official step caps.

Beyond our primary GPT-6 Astra (\texttt{xhigh} reasoning) runs, we evaluate the open-weight Qwen3.8-Flash-Next across 252 unseen RoboDojo episodes spanning three layout banks (two episodes per bank on the 30 single-layout tasks, and one standard plus one randomized episode per bank on the 12 paired tasks), matching the evaluation scale of uni-robot-agent~\citep{openrua}.

\paragraph{Test inputs for \rsi{}.}
These evaluations use frozen read-only skills and provide no live score feedback, mid-episode resets, simulator depth, or hidden object states. Spatial perception uses only RGB images, calibrated camera intrinsics and extrinsics, SAM~3~\citep{sam3} masks, and MoGe-2~\citep{moge2} monocular geometry. We trained this MoGe-2 checkpoint in-house.

\subsection{RoboDojo Performance and Layout Generalization}\label{sec:robodojo_main}

\begin{figure}[H]
  \centering
  \includegraphics[width=\linewidth]{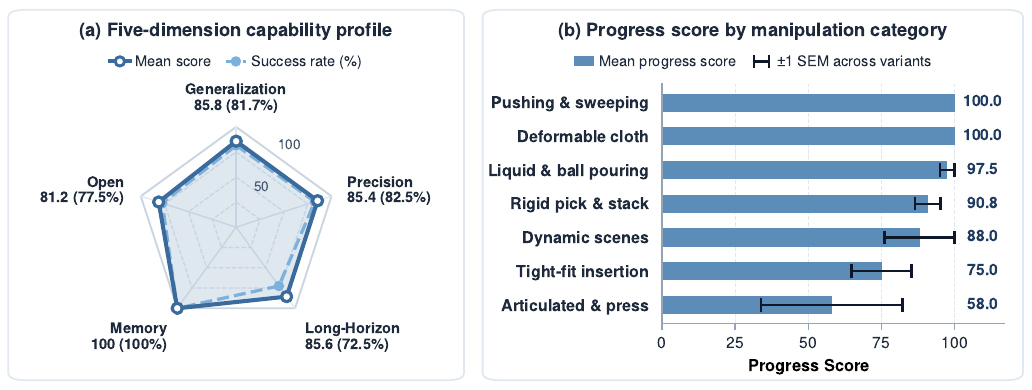}
  \caption{\textbf{Local \rsi{} performance across 270 RoboDojo episodes (54 task variants).} (a)~Five-dimension capability profile showing mean progress scores and success rates (SR). (b)~Mean progress scores ($\pm 1$\,SEM across variants) grouped by manipulation category.}
  \label{fig:sim_results}
\end{figure}

\begin{figure}[t]
  \centering
  \includegraphics[width=.90\linewidth]{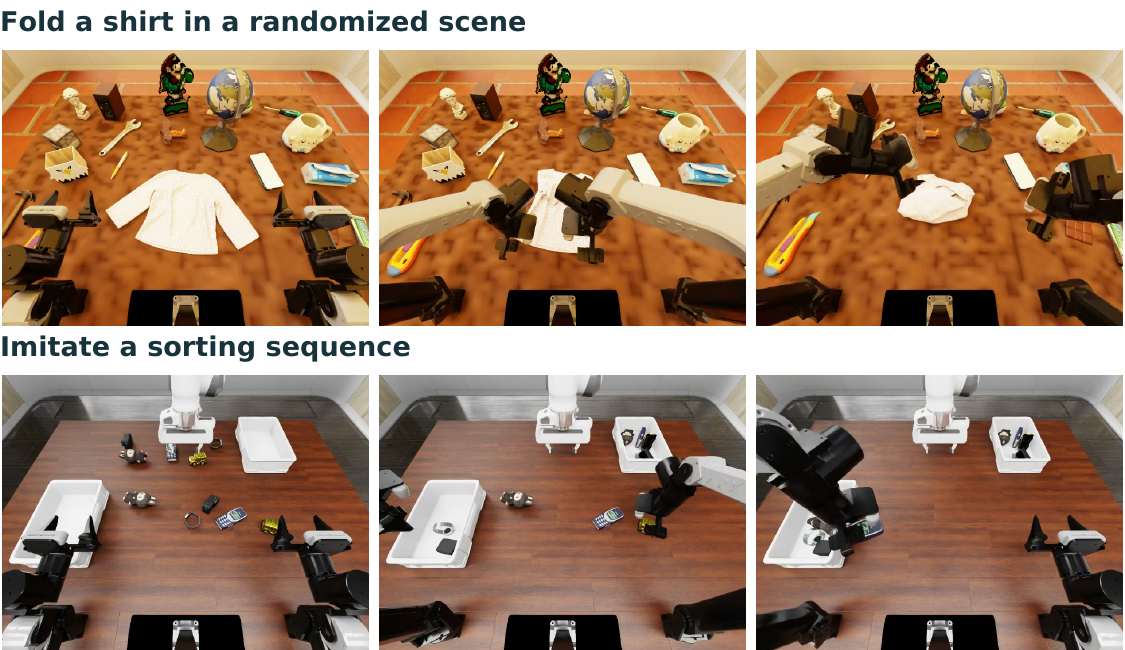}
  \caption{\textbf{Representative rollouts scoring 100/100.} Top: randomized bimanual shirt folding amid tabletop clutter. Bottom: reproducing a demonstrated sorting sequence across 68 program turns and 1,156 native actions.\looseness=-1}
  \label{fig:capabilities}
\end{figure}

Across 270 episodes, \rsi{} achieves a five-dimension macro score of \textbf{87.60\,$\pm$\,1.88} and a macro success rate of \textbf{82.83\%} (221/270 full-credit episodes), solving all five evaluation layouts on \textbf{39 of 54} task variants (Figure~\ref{fig:sim_results}a). \emph{Memory} reaches \textbf{100.0} across all 30 episodes, including a 68-turn, 1,156-action sequence-imitation episode lasting 43.9 minutes (Figure~\ref{fig:capabilities}), while \emph{Generalization} (85.8), \emph{Long-Horizon} (85.6), \emph{Precision} (85.4), and \emph{Open} (81.2) all score above 81.

By category (Figure~\ref{fig:sim_results}b), pushing and sweeping (five variants) and cloth folding (both layouts, Figure~\ref{fig:capabilities}) score \textbf{100.0}. Liquid and ball pouring averages \textbf{97.5} (19/20 full credit), and rigid pick-and-stack tasks average \textbf{90.8} across 23 variants. Tight-fit insertion averages \textbf{75.0} across 11 variants, with full credit on tubes and 15.0 on keys. Articulated tasks average \textbf{58.0}, with full credit on xylophone playing and button pressing and 16.0 on hanging headphones and placing a laptop upright. RGB views give no direct measure of contact forces, and errors accumulate across grasps.

On \textbf{11 of 12} paired \emph{Generalization} tasks, \rsi{} reused the standard-layout skill unchanged on randomized layouts (Appendix~\ref{sec:case-learning}). Eight of those skills earned full credit on all five randomized layouts. Only bowl stacking required a separate skill. Across all twelve pairs, the mean score was \textbf{84.3} on randomized layouts and \textbf{87.2} on standard layouts (Table~\ref{tab:reuse}). On randomized layouts, cloth folding, pouring, pushing, and sweeping scored \textbf{100.0}. Insertion and articulated tasks averaged 52.7.

\begin{table}[htbp]
\centering\small\setlength{\tabcolsep}{4.5pt}\renewcommand{\arraystretch}{1.15}
\caption{\textbf{Standard-to-randomized generalization on the 12 paired RoboDojo tasks.} \rsi{} reuses unmodified standard-layout skills on 11/12 randomized variants; historical baselines~\citep{robodojo,embodiedevo,hexashell,pyrualean} are taken from the official leaderboard (Q0-Preview uses Claude Opus~5.5; others use GPT-6 Astra).}
\label{tab:reuse}
\newcommand{\toms}[2]{\makebox[2.30em][r]{#1}\,{\scriptsize$\pm$\,\makebox[1.25em][l]{#2}}}
\newcommand{\tom}[1]{\makebox[2.30em][r]{#1}\phantom{\,{\scriptsize$\pm$\,\makebox[1.25em][l]{0.0}}}}
\newcommand{\tohd}[1]{\makebox[2.30em][r]{#1}\phantom{\,{\scriptsize$\pm$\,\makebox[1.25em][l]{0.0}}}}
\newcommand{\ton}[1]{\makebox[2.05em][r]{#1}}
\newcommand{\tow}[1]{\makebox[2.65em][r]{#1}}
\begin{tabular*}{\linewidth}{@{\extracolsep{\fill}}l cc cc cccc@{}}
\toprule
& \multicolumn{2}{c}{Standard} & \multicolumn{2}{c}{Randomized} & \multicolumn{4}{c}{Randomized Score by Category} \\
\cmidrule(lr){2-3}\cmidrule(lr){4-5}\cmidrule(l){6-9}
Method & \tohd{Score} & SR (\%) & \tohd{Score} & SR (\%) & Def./Pour & Push/Swp. & Rigid & Ins./Art. \\
\midrule
GPT-6 Astra        & \tom{35.3}                & \ton{32.7}          & \tom{31.4}                & \ton{28.3}          & \tow{38.0}           & \tow{26.0}           & \ton{48.8}          & \ton{1.5} \\
EmbodiedEvo        & \tom{34.6}                & \ton{30.3}          & \tom{35.9}                & \ton{31.3}          & \tow{61.2}           & \tow{44.0}           & \ton{40.8}          & \ton{5.3} \\
HexaShell-Preview  & \tom{43.3}                & \ton{38.0}          & \tom{35.2}                & \ton{31.0}          & \tow{15.6}           & \tow{50.0}           & \ton{54.7}          & \ton{5.7} \\
PyRUA-Lean         & \tom{50.5}                & \ton{45.3}          & \tom{46.1}                & \ton{41.0}          & \tow{32.0}           & \tow{50.0}           & \ton{67.4}          & \ton{17.3} \\
Q0-Preview         & \tom{64.8}                & \ton{58.7}          & \tom{63.3}                & \ton{58.7}          & \tow{74.8}           & \tow{64.0}           & \ton{80.0}          & \ton{27.2} \\
\midrule
\textbf{KARD-RSI} & \toms{\textbf{87.2}}{3.8} & \ton{\textbf{83.3}} & \toms{\textbf{84.3}}{4.2} & \ton{\textbf{80.0}} & \tow{\textbf{100.0}} & \tow{\textbf{100.0}} & \ton{\textbf{90.8}} & \ton{\textbf{52.7}} \\
\bottomrule
\end{tabular*}
\end{table}

\subsection{Cross-Simulator Transfer on RoboTwin~2.0}\label{sec:robotwin}

To run the \rsi{} harness on RoboTwin~2.0, we changed only the robot station settings (grasp offset, step counting, and workspace bounds). We kept the planning loop, active wrist views, SAM~3 and MoGe-2 tools, two-view triangulation, and skill review. We developed new task skills on Clean scenes without simulator depth or demonstrations.

On 60 unseen episodes, \rsi{} achieved \textbf{96.7\%} success on Clean scenes (29/30), \textbf{93.3\%} on Randomized scenes (28/30), and \textbf{95.0\%} overall (Table~\ref{tab:robotwin}). This exceeds the demonstration-trained IL, VLA, and world-action policies and RoboScript (87.5\%), which starts from one demonstration per task.

\begin{table}[htbp]
\centering\small\setlength{\tabcolsep}{6pt}\renewcommand{\arraystretch}{1.12}
\caption{\textbf{Cross-simulator evaluation on 10 stratified RoboTwin~2.0~\citep{robotwin2} tasks (\% success).} \rsi{} skills develop over two Clean practice episodes without demonstrations and are tested frozen across 30 Clean and 30 Randomized unseen episodes.}
\label{tab:robotwin}
\newcommand{\rtm}[1]{\makebox[2.30em][r]{#1}}
\begin{tabular*}{0.78\linewidth}{@{\extracolsep{\fill}}l l ccc@{}}
\toprule
Method & Type & Clean\,$\uparrow$ & Rand.\,$\uparrow$ & Avg.\,$\uparrow$ \\
\midrule
DP3~\citep{dp3}                                          & IL    & \rtm{51.7}          & \rtm{3.4}           & \rtm{27.6} \\
$\pi_{0.5}$~\citep{pi05}                                 & VLA   & \rtm{72.3}          & \rtm{46.1}          & \rtm{59.2} \\
GO-3 Nano~\citep{go3nano}                                & VLA   & \rtm{86.2}          & \rtm{74.6}          & \rtm{80.4} \\
Motus~\citep{motus}                                      & WAM   & \rtm{83.9}          & \rtm{86.3}          & \rtm{85.1} \\
\midrule
RoboScript~\citep{fang2026worldincontextlearningagentic} & Agent & \rtm{86.0}          & \rtm{89.0}          & \rtm{87.5} \\
\midrule
\textbf{KARD-RSI}                                     & Agent & \rtm{\textbf{96.7}} & \rtm{\textbf{93.3}} & \rtm{\textbf{95.0}} \\
\bottomrule
\end{tabular*}
\end{table}

Seven tasks reach 6/6, including can-to-pot transfer, 3D block size ranking, microwave opening, and two-arm roller grasping. The other three reach 5/6. On Randomized scenes, \rsi{} reaches \textbf{100.0\%} on 3D size ranking and two-arm grasping, \textbf{100.0\%} on microwave opening (versus 26.0\% for GO-3 Nano), and \textbf{91.7\%} on container and relative placement (versus 67.5--82.5\% for RoboScript). Episodes use \textbf{25.8\%} of the official step caps on average, without hitting step, program-turn, or wall-time limits in any episode.

\subsection{Evaluation with Open-Weight Models}\label{sec:transfer}

We also tested \rsi{} with Qwen3.8-Flash-Next on 252 unseen RoboDojo episodes, using RGB views without demonstrations or weight updates (Table~\ref{tab:transfer}). With the same model and evaluation scale, \rsi{} scored \textbf{36.8\,$\pm$\,2.7} (29.6\% macro SR, 71/252 full credit) versus \textbf{31.4} for uni-robot-agent (25.0\% macro SR). It exceeded the VLA and world-action baselines and outscored GPT-6 Astra with RoboProbe (29.0) overall and on four of five dimensions.

\begin{table}[htbp]
\centering\small\setlength{\tabcolsep}{4pt}\renewcommand{\arraystretch}{1.12}
\caption{\textbf{Open-weight VLM evaluation on RoboDojo~\citep{robodojo}.} Dimension scores and five-dimension macro average without simulator depth. Upper block: historical leaderboard baselines~\citep{pi05,robodojo,galaxeag05}. Lower block: 252 unseen-layout episodes across 54 variants compared against uni-robot-agent~\citep{openrua}; GAP combines VLM planning with $\pi_{0.5}$.}
\label{tab:transfer}
\newcommand{\tqn}[1]{\makebox[2.05em][r]{#1}}
\begin{tabular*}{\linewidth}{@{\extracolsep{\fill}}l l ccccc c@{}}
\toprule
Model & Harness & Gen. & Prec. & LH & Mem. & Open & Avg.\,$\uparrow$ \\
\midrule
$\pi_{0.5}$          & --               & \tqn{13.4}          & \tqn{12.4}          & \tqn{23.5}          & \tqn{5.9}           & \tqn{2.0}           & \tqn{11.4} \\
OpenWAM-$\alpha$     & --               & \tqn{20.7}          & \tqn{18.5}          & \tqn{34.9}          & \tqn{10.4}          & \tqn{1.4}           & \tqn{17.2} \\
GalaxeaVLA-G0.5      & --               & \tqn{18.5}          & \tqn{28.2}          & \tqn{44.1}          & \tqn{8.6}           & \tqn{1.7}           & \tqn{20.2} \\
GPT-6 Astra          & RoboProbe        & \tqn{33.4}          & \tqn{12.7}          & \tqn{21.5}          & \tqn{43.0}          & \tqn{34.4}          & \tqn{29.0} \\
\midrule
Qwen3.8-Flash-Next   & RoboProbe        & \tqn{0.4}           & \tqn{0.8}           & \tqn{3.8}           & \tqn{0.0}           & \tqn{4.6}           & \tqn{1.9} \\
Qwen3.8-Flash-Next   & RPent            & \tqn{9.2}           & \tqn{8.0}           & \tqn{12.4}          & \tqn{5.6}           & \tqn{3.5}           & \tqn{7.8} \\
Qwen3.8-Flash-Next   & GAP (Hybrid)     & \tqn{19.3}          & \tqn{16.5}          & \tqn{28.9}          & \tqn{16.7}          & \tqn{23.8}          & \tqn{21.0} \\
DeepSeek-V4.1-Flash  & uni-robot-agent  & \tqn{20.4}          & \tqn{16.2}          & \tqn{14.8}          & \tqn{38.3}          & \tqn{45.8}          & \tqn{27.1} \\
Qwen3.8-Flash-Next   & uni-robot-agent  & \tqn{21.6}          & \tqn{10.2}          & \tqn{23.8}          & \tqn{\textbf{54.7}} & \tqn{\textbf{46.7}} & \tqn{31.4} \\
\textbf{Qwen3.8-Flash-Next} & \textbf{KARD-RSI} & \tqn{\textbf{29.6}} & \tqn{\textbf{26.9}} & \tqn{\textbf{29.6}} & \tqn{52.6} & \tqn{45.2} & \tqn{\textbf{36.8}} \\
\bottomrule
\end{tabular*}
\end{table}

On \emph{Memory} (52.6 versus 54.7) and \emph{Open} (45.2 versus 46.7), which mainly test visual understanding and state tracking, Qwen3.8-Flash-Next performs similarly with both harnesses.

The largest gains come in \emph{Precision} (\textbf{26.9 versus 10.2}, $+16.7$), \emph{Generalization} (\textbf{29.6 versus 21.6}, $+8.0$), and \emph{Long-Horizon} (\textbf{29.6 versus 23.8}, $+5.8$). On these tasks, open-weight models often miscalculate coordinates or move on after a missed grasp. In \rsi{}, runtime tools check 3D coordinates and the frozen skill specifies what to verify after each step.

\FloatBarrier

\section{Task Comparisons, Ablations, and Failure Modes}\label{sec:analysis_ablation}

\subsection{What Can the Robot Verify After a Motion?}\label{sec:task_cases}

Both versions must check whether a motion achieved its goal. Table~\ref{tab:cases} compares four tasks that require different kinds of evidence. Layouts, sample sizes, and access to prior experience differ across runs, so the counts cannot isolate the effect of a design choice.

\begin{table}[H]
\centering\small\setlength{\tabcolsep}{4pt}\renewcommand{\arraystretch}{1.10}
\caption{\textbf{Full-credit episodes on four RoboDojo tasks.} For \emph{Fold Clothes} we show only the randomized layouts. Sections~\ref{sec:official} and~\ref{sec:results} describe the protocols.}
\label{tab:cases}
\begin{tabular*}{\linewidth}{@{\extracolsep{\fill}}lccc@{}}
\toprule
Task & \lite{} (official) & \uni{} (local) & \rsi{} (local) \\
\midrule
Fold Clothes (randomized) & 21/25 & 1/3 & 5/5\\
Insert Tubes & 50/50 & 3/3 & 5/5\\
Insert Key & 29/50 & 3/3 & 0/5\\
Play Xylophone & 5/50 & 1/3 & 5/5\\
\bottomrule
\end{tabular*}
\end{table}

\paragraph{Verifying contact.}
On randomized shirt folding, \uni{} scored 20, 100, and 20 locally. These scores alone cannot identify a missed grasp. The \rsi{} trace in Figure~\ref{fig:skill-evolution} shows how a test lift can resolve that uncertainty. For key insertion, the agent must check the blade against the slot even if the gripper reaches its target. \uni{} earned full credit in all three local trials. \rsi{} scored 15 in each of five trials.

\paragraph{Verifying a sequence.}
A final view can show whether a tube sits in its rack. It cannot tell the robot which bars a mallet struck or in what order. For \emph{Play Xylophone}, the agent must track the strikes as they occur. Section~\ref{sec:realworld} illustrates how a wrist view can reveal that a mallet has slipped during a physical rollout.

\subsection{Component Ablations}\label{sec:ablation}

We vary one component of \rsi{} at a time on 24 task--layout pairs, using four layouts each for coin insertion, randomized cloth folding, the stacking toy, object classification, block sweeping, and vase pouring (Table~\ref{tab:ablation}). We withhold the task skill, replace cross-run review with raw practice notes (Section~\ref{sec:learning}), disable wrist-view helpers (Section~\ref{sec:active}), remove 3D tools (Section~\ref{sec:perception}), or disable stage budgets and home-return checks (Section~\ref{sec:budgets}). The last condition retains the known step limit. It does not test \uni{}'s video-based estimate.

\begin{table}[htbp]
\centering\small\setlength{\tabcolsep}{4pt}\renewcommand{\arraystretch}{1.15}
\caption{\textbf{Component ablations for \rsi{} on 24 RoboDojo task--layout pairs (mean $\pm$ 1\,SE).} Contact-Rich excludes the eight classification and sweeping episodes, which score 100 in all conditions. API cost follows \$1.25, \$0.125, and \$10.00 per $10^6$ uncached input, cached input, and output tokens.}
\label{tab:ablation}
\newcommand{\taov}[2]{\makebox[2.20em][r]{#1}\,{\scriptsize$\pm$\,\makebox[1.35em][l]{#2}}}
\newcommand{\tacr}[2]{\makebox[2.20em][r]{#1}\,{\scriptsize$\pm$\,\makebox[1.85em][l]{#2}}}
\newcommand{\tanm}[1]{\makebox[2.10em][r]{#1}}
\begin{tabular*}{\linewidth}{@{\extracolsep{\fill}}l cc c ccc@{}}
\toprule
& \multicolumn{2}{c}{Overall} & Contact-Rich & \multicolumn{3}{c}{Episode Overhead} \\
\cmidrule(lr){2-3}\cmidrule(lr){4-4}\cmidrule(l){5-7}
Configuration & Score $\uparrow$ & SR (\%) $\uparrow$ & Score $\uparrow$ & Budget (\%) $\downarrow$ & Programs $\downarrow$ & API Cost (\$) $\downarrow$ \\
\midrule
w/o Task skill           & \taov{78.3}{7.9}          & \tanm{75.0}          & \tacr{67.5}{10.9}         & \tanm{70.9}          & \tanm{34.1}          & \tanm{1.30} \\
w/o Budget planning      & \taov{80.0}{7.5}          & \tanm{75.0}          & \tacr{70.0}{10.5}         & \tanm{69.9}          & \tanm{37.8}          & \tanm{1.42} \\
w/o Cross-run review     & \taov{80.8}{6.8}          & \tanm{70.8}          & \tacr{71.2}{9.3}          & \tanm{68.9}          & \tanm{35.8}          & \tanm{1.43} \\
w/o Metric spatial tools & \taov{85.0}{6.3}          & \tanm{79.2}          & \tacr{77.5}{8.9}          & \tanm{67.5}          & \tanm{35.5}          & \tanm{1.35} \\
w/o Active view support  & \taov{90.0}{5.5}          & \tanm{87.5}          & \tacr{85.0}{8.1}          & \tanm{\textbf{60.2}} & \tanm{35.8}          & \tanm{1.33} \\
\midrule
\textbf{Full system}     & \taov{\textbf{95.0}}{3.7} & \tanm{\textbf{91.7}} & \tacr{\textbf{92.5}}{5.4} & \tanm{62.8}          & \tanm{\textbf{29.8}} & \tanm{\textbf{1.24}} \\
\bottomrule
\end{tabular*}
\end{table}

Classification and sweeping score 100 throughout. On 16 contact-rich episodes, the mean drops from \textbf{92.5} to \textbf{67.5--85.0}. Without the task skill, coin insertion scores 40 and vase pouring 50. Coin insertion scores 60 without geometry tools or review. Without review, stale scene values in raw notes lower the stacking toy score to 70. Randomized cloth folding scores 35 without budget planning and 60 without active views or geometry tools. Disabling wrist-view helpers saves steps (60.2\% vs.\ 62.8\%) but reduces accuracy on occluded cloth edges and narrow slots. All ablations increase program turns (34.1--37.8 vs.\ 29.8) and API cost (\$1.30--\$1.43 vs.\ \$1.24).

\subsection{Major Failure Modes}\label{sec:failures}

Even with the full \rsi{} harness, the agent often stopped too soon. Of 49 incomplete RoboDojo episodes with GPT-6 Astra, 39 ended with \texttt{finish}, six reached the wall-time limit, two hit the step limit, and two ended early. All three RoboTwin~2.0 failures ended with \texttt{finish}. Of 181 incomplete Qwen3.8-Flash-Next episodes, 108 ended with \texttt{finish}, 28 reached the wall-time limit, and 14 hit the step limit. The traces show three recurring errors.
\begin{itemize}
  \item \textbf{Premature completion under occluded views.} An angled or partly blocked view can make a tilted object or a partly inserted piece look correctly placed.
  \item \textbf{Tight-clearance jamming without force feedback.} In key insertion (mean score 15.0), RGB views give little indication of a jam. The agent may repeat small shifts until time or steps run out.
  \item \textbf{Pose drift across successive grasps.} When hanging headphones, closing a laptop, and placing it in a stand (mean score 16.0), small errors in early grasps shift later contacts.
\end{itemize}

\clearpage
\section{Analysis of Skill Evolution and Runtime Cost}\label{sec:reuse}

\rsi{} can use a reviewed task skill across many layouts. We therefore report the cost of practice separately from the cost of running the frozen skill. Both measurements refer to the original \rsi{} protocol.

\subsection{Practice Budget and Skill Reuse}\label{sec:lineage}

\begin{figure}[htbp]
  \centering
  \includegraphics[width=\linewidth,trim=15bp 8.4bp 8bp 16.2bp,clip]{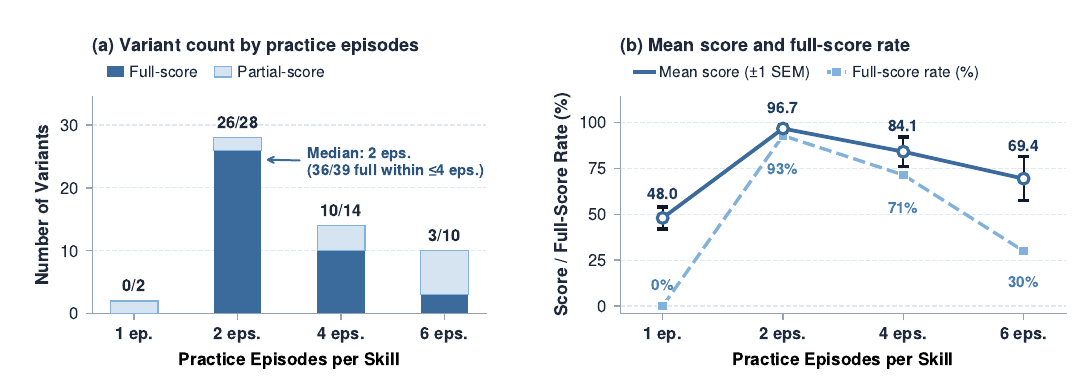}
  \caption{\textbf{Practice episodes per skill across the 54 RoboDojo variants.} (a)~Full-score (100 in all five episodes) and partial-score variants grouped by practice-episode count. (b)~Group mean progress score ($\pm 1$\,SEM) and full-score variant rate.}
  \label{fig:lineage}
\end{figure}

Because 11 randomized variants reuse standard-layout skills, 43 frozen skills cover all 54 RoboDojo variants. Across these skills, the median cost was \textbf{2 practice episodes} and \textbf{2 review passes}. Of the 43 skills, 34 took at most four practice episodes and none took more than six. Among the 39 variants that score 100 in all five episodes, 36 use skills built from at most four practice episodes (Figure~\ref{fig:lineage}). Harder contact tasks typically required more practice.

On RoboTwin~2.0, building all 10 skills from scratch without demonstrations takes two Clean practice episodes (20/20 successful, with three resets total) and one review pass per task, using 67.1\,M input tokens (95.0\% cache hit) and 724\,k output tokens, or \textbf{\$1.94 per task}.

\subsection{Runtime Overhead and Prompt-Cache Efficiency}\label{sec:runtime_cost}

Table~\ref{tab:cost} reports per-episode simulator steps, program turns, and token usage across the 270 RoboDojo episodes and 60 RoboTwin~2.0 episodes. On RoboDojo (step caps of 200--1,900 with return-home required), episodes use a mean of 65.5\% of the step cap (526.3 steps), 28.7 counted programs, and 6.5 zero-step queries on cached views. On shorter RoboTwin~2.0 tasks, episodes use 25.8\% of the step cap (148.5 steps) and 11.7 counted programs in 11.6 minutes of wall time (median 9.6 minutes). 

Because the prompt prefix and turn history remain append-only across program turns, \textbf{96.8\%} of RoboDojo input tokens (1.643\,B of 1.698\,B, leaving 55\,M uncached across 270 runs) and \textbf{94.9\%} of RoboTwin~2.0 input tokens are served from prompt cache, yielding mean API costs of \textbf{\$1.53} and \textbf{\$0.53} (median \$0.39) per episode.

\begin{table}[htbp]
\centering\small\setlength{\tabcolsep}{5pt}\renewcommand{\arraystretch}{1.12}
\caption{\textbf{Per-episode step counts, program turns, and token usage on RoboDojo and RoboTwin~2.0.} Reported as mean $\pm$ 1\,SE and empirical quantiles; API cost follows \$1.25, \$0.125, and \$10.00 per $10^6$ uncached input, cached input, and output tokens.}
\label{tab:cost}
\newcommand{\tcms}[2]{\makebox[3.25em][r]{#1}\,{\scriptsize$\pm$\,\makebox[1.95em][l]{#2}}}
\newcommand{\tcqa}[1]{\makebox[1.85em][r]{#1}}
\newcommand{\tcqb}[1]{\makebox[2.30em][r]{#1}}
\newcommand{\tcqc}[1]{\makebox[2.30em][r]{#1}}
\newcommand{\tcqd}[1]{\makebox[2.30em][r]{#1}}
\newcommand{\tcqe}[1]{\makebox[2.80em][r]{#1}}
\begin{tabular*}{\linewidth}{@{\extracolsep{\fill}}l c ccccc@{}}
\toprule
& & \multicolumn{5}{c}{Quantiles} \\
\cmidrule(l){3-7}
Per-Episode Metric & Mean $\pm$ SE & 0\% & 25\% & 50\% & 75\% & 100\% \\
\midrule
\multicolumn{7}{@{}l}{\emph{RoboDojo (270 evaluation episodes across 54 variants; 96.8\% prompt-cache hit)}} \\
Native step budget used (\%)    & \tcms{65.5}{1.2}      & \tcqa{14.8} & \tcqb{50.4}  & \tcqc{66.3}  & \tcqd{78.9}  & \tcqe{100.0} \\
Native simulator steps          & \tcms{526.3}{17.7}    & \tcqa{39}   & \tcqb{302}   & \tcqc{434}   & \tcqd{741}   & \tcqe{1,397} \\
Counted program executions      & \tcms{28.7}{0.9}      & \tcqa{3}    & \tcqb{17}    & \tcqc{26}    & \tcqd{38}    & \tcqe{73} \\
Zero-step measurement queries   & \tcms{6.5}{0.5}       & \tcqa{0}    & \tcqb{0}     & \tcqc{4}     & \tcqd{10}    & \tcqe{33} \\
Runtime tool calls              & \tcms{51.8}{1.8}      & \tcqa{10}   & \tcqb{29}    & \tcqc{47}    & \tcqd{69}    & \tcqe{137} \\
Input tokens (k)                & \tcms{6,288.2}{273.6} & \tcqa{417}  & \tcqb{2,434} & \tcqc{5,435} & \tcqd{9,473} & \tcqe{19,551} \\
Output tokens (k)               & \tcms{51.7}{2.4}      & \tcqa{5.2}  & \tcqb{23.1}  & \tcqc{42.5}  & \tcqd{64.6}  & \tcqe{214.6} \\
\midrule
\multicolumn{7}{@{}l}{\emph{RoboTwin~2.0 (60 evaluation episodes across 10 tasks; 94.9\% prompt-cache hit)}} \\
Native step budget used (\%)    & \tcms{25.8}{1.9}      & \tcqa{5.2}  & \tcqb{18.7}  & \tcqc{23.8}  & \tcqd{27.2}  & \tcqe{86.7} \\
Native simulator steps          & \tcms{148.5}{12.0}    & \tcqa{63}   & \tcqb{92}    & \tcqc{107}   & \tcqd{192}   & \tcqe{520} \\
Counted program executions      & \tcms{11.7}{0.7}      & \tcqa{4}    & \tcqb{8}     & \tcqc{10}    & \tcqd{14}    & \tcqe{39} \\
Zero-step measurement queries   & \tcms{7.5}{0.5}       & \tcqa{3}    & \tcqb{5}     & \tcqc{6}     & \tcqd{9}     & \tcqe{24} \\
Runtime tool calls              & \tcms{24.1}{1.4}      & \tcqa{9}    & \tcqb{17}    & \tcqc{19}    & \tcqd{29}    & \tcqe{74} \\
Episode wall time (min)         & \tcms{11.6}{0.8}      & \tcqa{4.5}  & \tcqb{6.9}   & \tcqc{9.6}   & \tcqd{13.6}  & \tcqe{39.4} \\
Input tokens (k)                & \tcms{1,998.5}{194.7} & \tcqa{357}  & \tcqb{1,034} & \tcqc{1,372} & \tcqd{2,600} & \tcqe{8,760} \\
Output tokens (k)               & \tcms{16.9}{1.1}      & \tcqa{5.4}  & \tcqb{10.8}  & \tcqc{13.9}  & \tcqd{20.3}  & \tcqe{49.8} \\
API cost (\$)                   & \tcms{0.53}{0.04}     & \tcqa{0.16} & \tcqb{0.33}  & \tcqc{0.39}  & \tcqd{0.66}  & \tcqe{1.86} \\
\bottomrule
\end{tabular*}
\end{table}

\FloatBarrier
\section{Real-World Hardware Deployment}
\label{sec:realworld}

\begin{figure}[htbp]
  \centering
  \includegraphics[width=\linewidth]{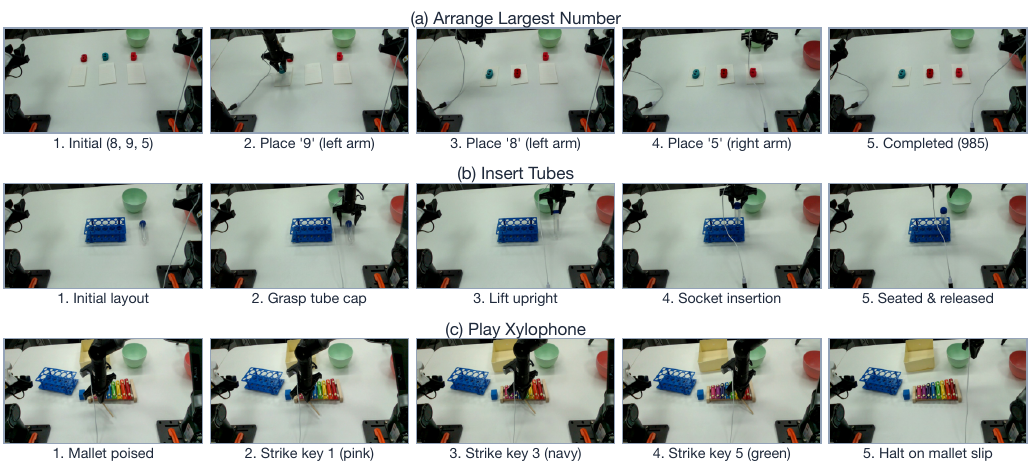}
  \caption{\textbf{End-to-end physical task execution on a dual-arm AgileX Piper platform.} Third-person sequences for three real-world RoboDojo tasks: (a)~\emph{Arrange Largest Number} (8, 9, 5 $\to$ 985); (b)~\emph{Insert Tubes} with a refractive transparent test tube; and (c)~\emph{Play Xylophone}, five key strikes followed by safe slip-triggered termination.}
  \label{fig:realworld_rollouts}
\end{figure}

\begin{figure}[htbp]
  \centering
  \includegraphics[width=\linewidth]{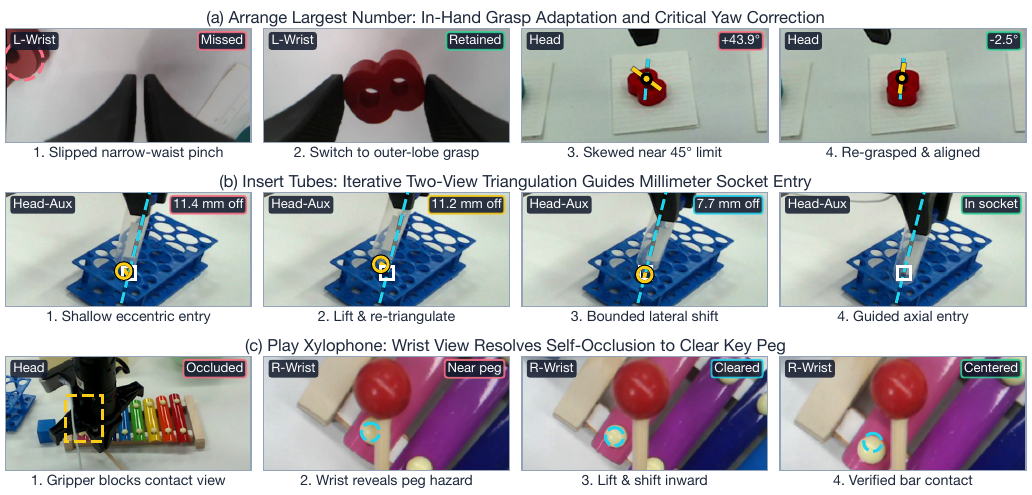}
  \caption{\textbf{Closed-loop diagnostic reasoning and online self-correction on physical hardware.} (a)~Switching from a slipped narrow-waist pinch to an outer-lobe grasp in the left wrist view, then re-grasping to correct a $+43.9^\circ$ yaw skew to $-2.5^\circ$; (b)~guiding a transparent tube into its rack socket via iterative two-view triangulation and bounded lateral shifts; and (c)~querying the right wrist camera when the gripper occludes the head view to clear a key-retaining peg before striking.}
  \label{fig:realworld_diag}
\end{figure}

Section~\ref{sec:task_cases} raised the question of how to verify a sequence of strikes. On a physical xylophone, the arm can reach the next key even after the mallet slips. We studied this and two other tasks on a dual-arm AgileX Piper with two calibrated fixed cameras and an RGB camera on each wrist (Figures~\ref{fig:realworld_rollouts} and~\ref{fig:realworld_diag}). \rsi{} used GPT-6 Astra with workspace, decision, and actuation limits, no live scores, and no mid-episode human resets.

For \emph{Arrange Largest Number} and \emph{Insert Tubes}, the agent wrote programs from live measurements without demonstrations or prior task skills. For \emph{Play Xylophone}, it used a skill acquired through practice.

\paragraph{Arrange Largest Number.}
To form 985 from the three digits, the robot assigned the 9 and 8 to the left arm and the 5 to the right by reachability (Figure~\ref{fig:realworld_rollouts}a). The left gripper lost the 8 at its narrow waist. Seeing empty jaws in the wrist view, the agent grasped a wider outer lobe (Figure~\ref{fig:realworld_diag}a). The placed digit leaned $43.9^\circ$, just inside the $45^\circ$ limit. The agent straightened it to $-2.5^\circ$. After recovering from a right-arm safety stop, it placed the 5, checked the sequence, and returned both arms home.

\paragraph{Insert Tubes.}
The blue cap was easy to grasp. Refraction made the depth of the clear tip unreliable (Figure~\ref{fig:realworld_rollouts}b). The agent triangulated the tip and socket in the two fixed views. The first rays missed by 11.3\,mm. Keeping the tube still, the agent reselected the points and reduced the gap to 2.9\,mm. On shallow contact, it lifted the tube, measured the offset again, and made small lateral corrections until the tube seated (Figure~\ref{fig:realworld_diag}b).

\paragraph{Play Xylophone.}
The first approach stalled. The robot separated the lift from the wrist rotation and grasped the mallet (Figure~\ref{fig:realworld_rollouts}c). From above, the gripper hid the mallet head. The right wrist camera showed it poised over the peg that holds the key in place. The agent shifted the strike inward onto the resonant bar (Figure~\ref{fig:realworld_diag}c). After five consecutive strikes, the smooth shaft slipped out of the unpadded jaws. The wrist view showed the fingers empty, and the robot stopped before attempting another strike.

\section{Related Work}\label{sec:related}

\noindent\textbf{Robot control.} Robot agents can use a learned policy to control motion or write programs that coordinate perception and action. SenseNova~\citep{sensenova} studies how a reasoning model works with an action policy to carry out a manipulation task. RoboDoctor~\citep{robodoctor} uses execution feedback to decide when to intervene and when to return control to the policy. RoboAware~\citep{roboaware} compares the outcomes of different policy families from the same physical state to learn which family to use at each stage. WorldScape-R$^2$SI~\citep{r2si} refines reusable skills while training the action model that executes them.

Programmatic control lets an agent issue an action and check its outcome in the same program. Agent as Policy~\citep{agp} brings planning, code generation, and execution into one online loop and studies how agents reuse saved procedures on physical robots. In PyRUA-Lean~\citep{pyrualean}, a Python cell can compose primitives, check intermediate results, and retry before returning the requested observations. HexaShell~\citep{hexashell} provides common perception and motion tools for simulated and physical robots, while uni-robot-agent~\citep{openrua} separates shared tools from model runtimes and environment adapters. With these interfaces, a program can specify when to check the outcome of a grasp.

\noindent\textbf{Perception and execution.} To determine whether a grasp is secure, an agent can inspect the contact region or observe whether the object moves with the gripper during a lift. In Embodied Agent Arena~\citep{embodiedagentarena}, agents sometimes identify the correct region of an object but choose a point where the intended action fails. Robo-Harness K1~\citep{roboharness} gives the agent tools for requesting geometric measurements from images. Auriga~\citep{auriga} combines calibrated measurements, trajectory previews, and execution checks to detect deviations from planned motion. World Action Agent~\citep{zhang2026worldactionagentharnessing} uses scene geometry to select views of the contact region, allowing the agent to preview and revise a proposed gripper pose before moving and correct remaining pose offsets in the same view during execution.

\noindent\textbf{Learning across episodes.} Execution feedback can also shape the skills and tools used in later attempts, or even how a team of agents divides its work. Voyager~\citep{voyager} accumulates executable skills through interaction, while EmbodiedEvo~\citep{embodiedevo} distills robot practice into reusable code and diagnostic lessons. PhysEvo~\citep{physevo} revises manipulation and diagnostic tools from execution traces. Evolving Agent Teams~\citep{eat} uses shared experience to reorganize the team, and RACaP~\citep{racap} evolves policy APIs, the agent harness, and its memory together.

How experience is stored shapes its use in a new scene. In their survey of in-context learning for robots, \citet{roboticl} describe how demonstrations and past interactions guide execution with model weights held fixed. WorldLines~\citep{worldlines} tests whether agents can track changes in a household and use the latest state to plan subsequent tasks. RoboScript~\citep{fang2026worldincontextlearningagentic} starts from one demonstration per task, rehearses in simulation, and freezes the resulting task memory for the agent to consult in new scenes. PyRUA-REAL~\citep{wang2026pyruarealrobotexplorationadaptive} refines executable skills through physical trials and studies how the resulting programs perform without an online agent. In KARD, the two designs differ in when a procedure becomes available. \rsi{} retains stage logic and outcome checks through cross-run review. \uni{} constructs them within the current episode. Both measure grasp poses and choose arm roles from live observations.

\section{Conclusion}\label{sec:conclusion}

A demonstration can show where to fold a sleeve. The robot still has to check that the cuff rises with the gripper. Both versions of KARD separate these outcome checks from the grasp poses the robot must measure in each scene. \rsi{} learns the checks through scored practice and cross-run review. It reused frozen skills on 11 of 12 paired RoboDojo tasks and used visual feedback to recover a slipped grasp and align a transparent tube on physical hardware.

Under the revised rules, \uni{} builds a task plan within each episode. When official RGB previews are available, their frames suggest what to check and their length helps the agent budget its steps. As of 22 December 2026, \lite{} achieved the highest average success rate (83.69\%) and placed second in mean score (85.45/100) in Separate mode on the RoboDojo Agent Track.

Two limitations remain. RGB-only observations provide no direct signal of contact forces during tight-clearance insertions or multi-step grasp chains, and multi-turn program execution with frontier VLMs still takes minutes per episode in wall-clock time. Future work includes incorporating force-torque feedback for fine contact recovery and distilling successful execution traces into faster open-weight models.

\FloatBarrier
\reportcredits
\bibliographystyle{assets/plainnat}
\begingroup
\raggedright
\interlinepenalty=10000
\bibliography{references}
\endgroup
\clearpage
\appendix
\FloatBarrier
\section{Tool Specifications and Execution Traces}\label{sec:design}
This appendix documents the \rsi{} tool interfaces and decision thresholds summarized in Section~\ref{sec:method}, followed by recorded full-episode execution traces illustrating skill evolution, active wrist perception, two-view 3D re-estimation, and budget-aware replanning.

\subsection{Tool Interfaces and Runtime Thresholds}\label{sec:supp-specs}

\paragraph{Active-view and metric perception tools.} Every captured frame is stored together with its camera calibration, so all geometric queries run on cached images at zero native-action cost. To move a wrist camera to a clearer view, \texttt{observe}, \texttt{look\_down}, \texttt{wrist\_relocate}, and \texttt{wrist\_view\_quaternion} compute reachable wrist poses aimed at a named feature using counted simulator steps. On stored frames, \texttt{locate(text, camera, pixel)} segments a named object with SAM~3~\citep{sam3}, lifts the mask to metric 3D points via MoGe-2~\citep{moge2}, and returns its center, size, and top height in the robot frame, with an optional pixel to select among multiple instances. \texttt{inspect(mode, target, camera)} fits geometric shapes to those points: a support plane ($3\,\mathrm{mm}$ inlier threshold), a circular opening rim (center, radius, and height), an oriented bounding rectangle with grasp yaw, or the main axis and tip of an elongated object, calibrating wrist-view depth against a visible support surface of known height. For point-level features, \texttt{rgb\_plane\_point} and \texttt{ray\_plane\_point} intersect calibrated camera rays with a known or fitted plane, while \texttt{triangulate\_pixels} computes the closest-approach midpoint of rays marked across two distinct views. In addition, \texttt{measure\_held} estimates in-gripper object offsets, and \texttt{check\_reach} checks kinematics before motion.\looseness=-1

\paragraph{Geometric verification thresholds.} Every geometric query returns diagnostic error metrics alongside 3D coordinates: plane inlier ratios, rim-fit RMS errors and arc coverage, and for two-view triangulation, the \emph{ray gap} (the shortest distance between the two rays). \texttt{triangulate\_pixels} rejects matches whose ray gap exceeds $3\,\mathrm{mm}$ or whose rays intersect at less than $5^\circ$.

\paragraph{Runtime budget rules.} In the episode working plan, the agent divides expected native actions across sub-goals alongside the return-home allowance, leaving roughly a 10\% usable margin and a fixed safety reserve $c_{\mathrm{reserve}} = 10$ native actions (return motions and explicitly marked final moves are exempt from the return-reserve check). Motion commands carry stage labels, and \texttt{subgoal\_done(name)} logs completed stages while estimating how many retries fit within the remaining budget at median cost. At the task level, the agent revises its working plan whenever a sub-goal fails twice, exceeds $1.5\times$ its planned budget, or leaves too few steps for later scoring stages. Read-only measurement programs on cached images cost zero native actions, with up to two consecutive read-only programs exempt from the 100-program limit.

\FloatBarrier
\subsection{Skill Evolution and Transfer Trace}\label{sec:case-learning}

\begin{figure}[htbp]
  \centering
  \includegraphics[width=1\linewidth]{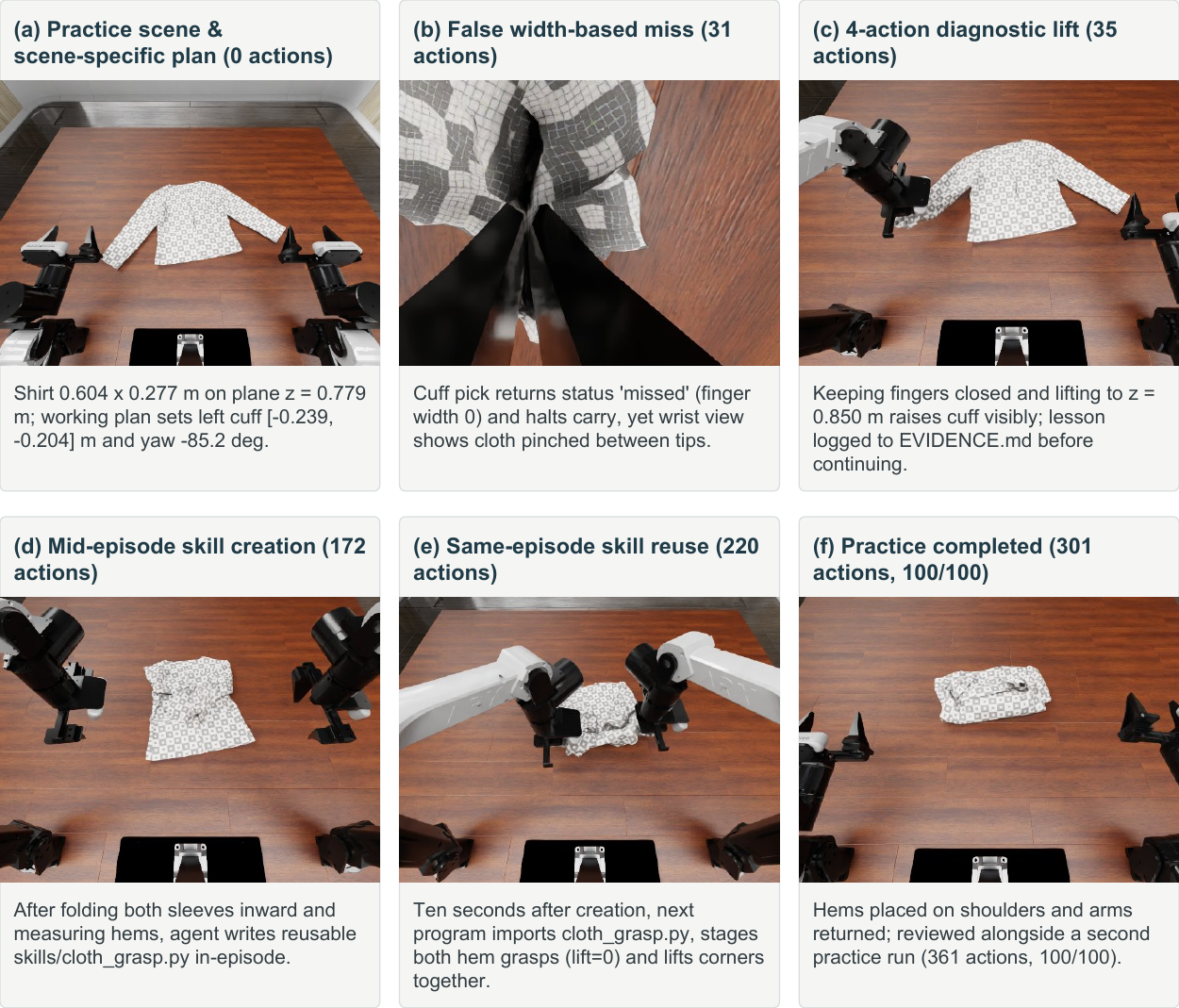}
  \caption{In-episode skill editing and reuse during cloth-folding practice (301 native actions). (a) Initial scene and episode-specific working plan. (b--c) When a width-based cuff pick reports \texttt{missed} despite pinched fabric in the wrist view, a 4-action closed-gripper lift confirms that the cuff is held and logs the rule in the workspace (\texttt{EVIDENCE.md}). (d--f) After folding both sleeves inward, the agent writes \texttt{skills/cloth\_grasp.py} mid-episode, imports it on the next program turn to prepare a two-arm hem lift, and completes the fold.}
  \label{fig:skill-evolution}
\end{figure}

\begin{figure}[htbp]
  \centering
  \includegraphics[width=0.92\linewidth]{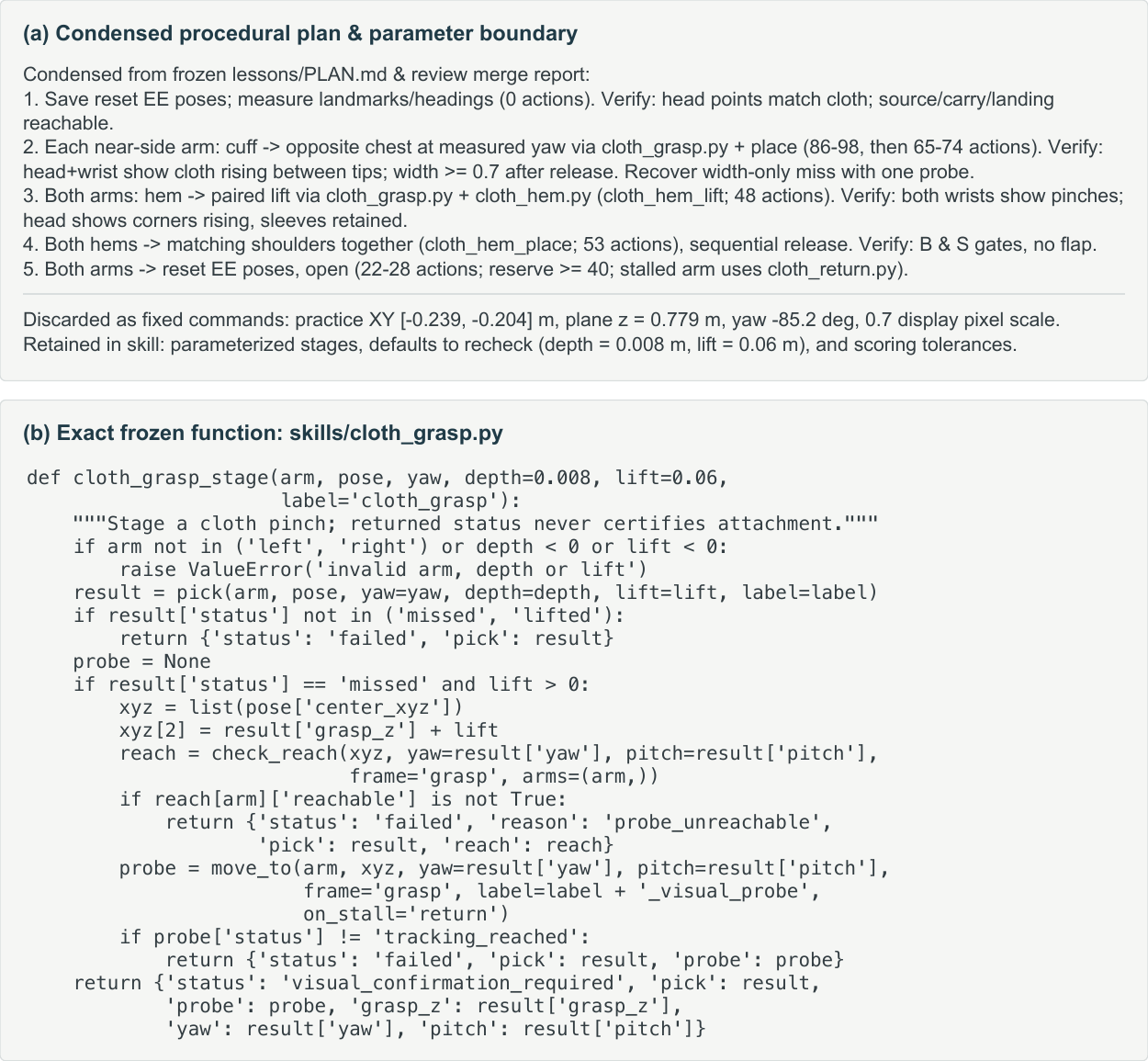}
  \caption{\textbf{Reviewed cloth-folding skill frozen after two practice episodes.} (a)~Review removes practice coordinates, table height ($0.779\,\mathrm{m}$), grasp yaw, and pixel scale while keeping the five-stage plan, visual verification checks (\texttt{B} and \texttt{S} denote body and sleeve geometry checks), defaults, and tolerances. (b)~Frozen \texttt{skills/cloth\_grasp.py} parameterizes local pose and yaw and triggers a reach-checked test lift when width checks report \texttt{missed}.\looseness=-1}
  \label{fig:skill-content}
\end{figure}

\begin{figure}[htbp]
  \centering
  \includegraphics[width=1\linewidth]{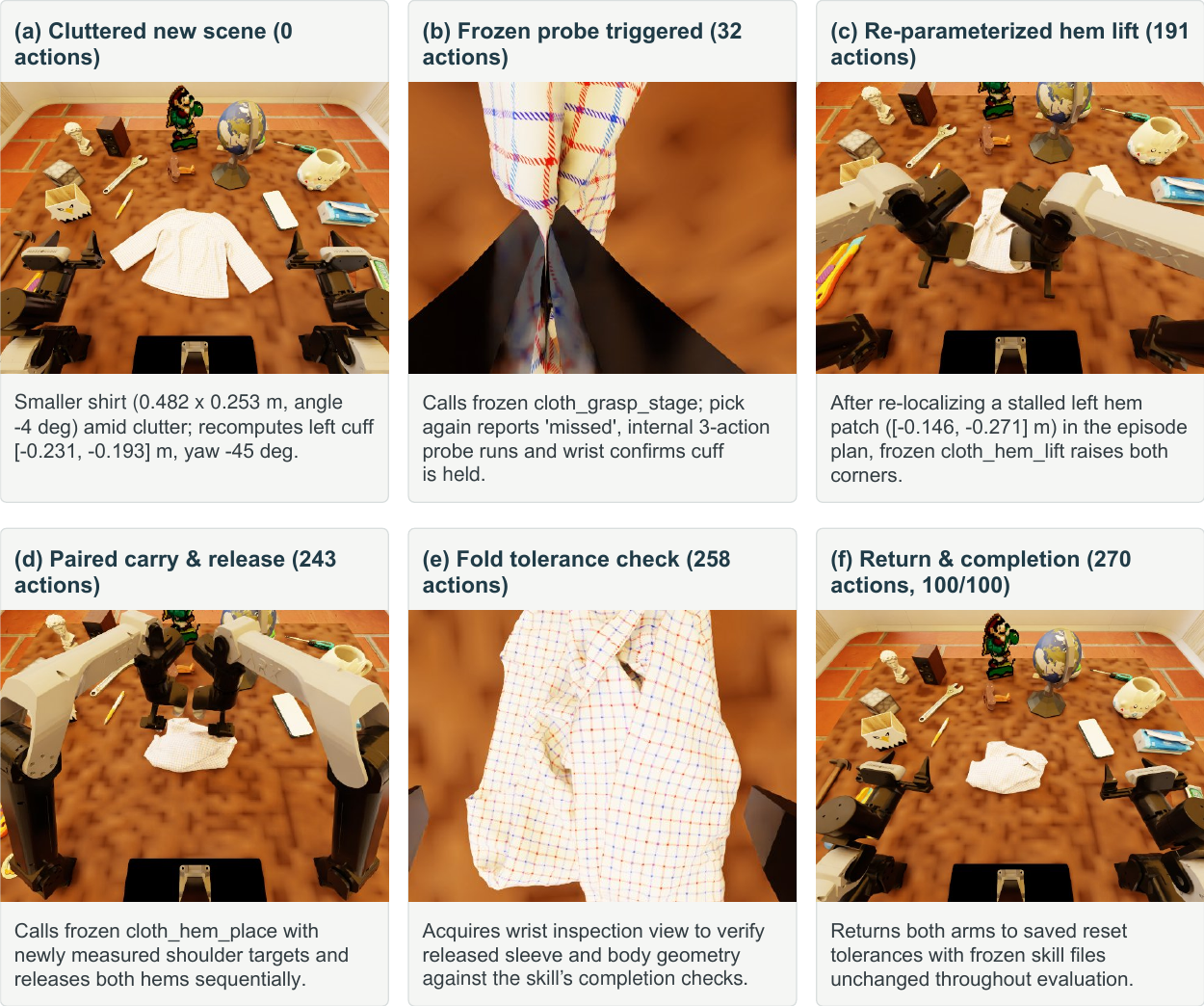}
  \caption{Applying the frozen cloth-folding skill to a randomized scene without score feedback (270 native actions). (a) Recomputing landmarks adapts grasp positions and angles to a smaller, rotated shirt amid tabletop clutter. (b) The frozen \texttt{cloth\_grasp\_stage} test lift recovers from another zero-width cuff pinch. (c--d) After re-localizing a stalled hem approach in the episode working plan, the frozen hem helpers lift and place both corners. (e--f) Wrist-view inspection verifies fold tolerances before both arms return.}
  \label{fig:skill-transfer}
\end{figure}

Figures~\ref{fig:skill-evolution}--\ref{fig:skill-transfer} trace mid-episode skill editing, cross-run review, and direct skill reuse across a complete cloth-folding example. During the practice episode in Figure~\ref{fig:skill-evolution}, the agent projects visible shirt landmarks onto the measured cloth plane ($z = 0.779\,\mathrm{m}$) and initializes an episode working plan with the current cuff positions and grasp angles (Figure~\ref{fig:skill-evolution}a). On the first cuff pick, thin fabric leaves the closed parallel fingers at zero opening; \texttt{pick} therefore returns \texttt{status: missed} and stops the planned transport motion even though the left-wrist image shows fabric pinched between the finger tips (Figure~\ref{fig:skill-evolution}b). Keeping the gripper closed, the agent runs a 4-action test lift ($71\,\mathrm{mm}$ upward), observes the cuff rise in both head and wrist views, records the finding, and completes both sleeve folds (Figure~\ref{fig:skill-evolution}c--d). Before starting the body fold, it turns this check into \texttt{cloth\_grasp\_stage} in \texttt{skills/cloth\_grasp.py}; on the next program turn, it imports that module, grasps both newly measured hem corners without an immediate lift, and raises both corners together to finish the episode in 301 native actions (Figure~\ref{fig:skill-evolution}e--f).

Review merges this episode with a second successful practice run (361 actions) into the frozen skill shown in Figure~\ref{fig:skill-content}, keeping the five-stage plan alongside modular helpers for cloth grasping and lift checks (\texttt{cloth\_grasp.py}), two-arm hem lift and placement (\texttt{cloth\_hem.py}), and stalled-arm recovery (\texttt{cloth\_return.py}).

Figure~\ref{fig:skill-transfer} shows this frozen skill applied without modification to a randomized evaluation layout containing a smaller, rotated checkered shirt ($0.48 \times 0.25\,\mathrm{m}$ at $-4^\circ$ orientation, compared with $0.60 \times 0.28\,\mathrm{m}$ at $10^\circ$ in practice) surrounded by tabletop clutter (Figure~\ref{fig:skill-transfer}a). Recomputing landmarks from current views supplies updated cuff poses and grasp angles to \texttt{cloth\_grasp\_stage}; when \texttt{pick} again reports \texttt{missed} on thin fabric, the helper runs a 3-action test lift and returns \texttt{visual\_confirmation\_required}, prompting the agent to confirm in head and wrist views that the cuff is held before carrying the sleeve across the shirt (Figure~\ref{fig:skill-transfer}b). When the next two-arm hem approach stalls on the left hover, the agent leaves the frozen skill unchanged, updates its episode working plan, moves the opposite wrist clear, remeasures the left hem corner, and calls the same \texttt{cloth\_hem} helpers to complete the body fold, verify fold tolerances from a wrist view, and return both arms to their home poses in 270 actions (Figure~\ref{fig:skill-transfer}c--f).

\subsection{Active Perception Trace}\label{sec:case-active}

\begin{figure}[htbp]
  \centering
  \includegraphics[width=1\linewidth]{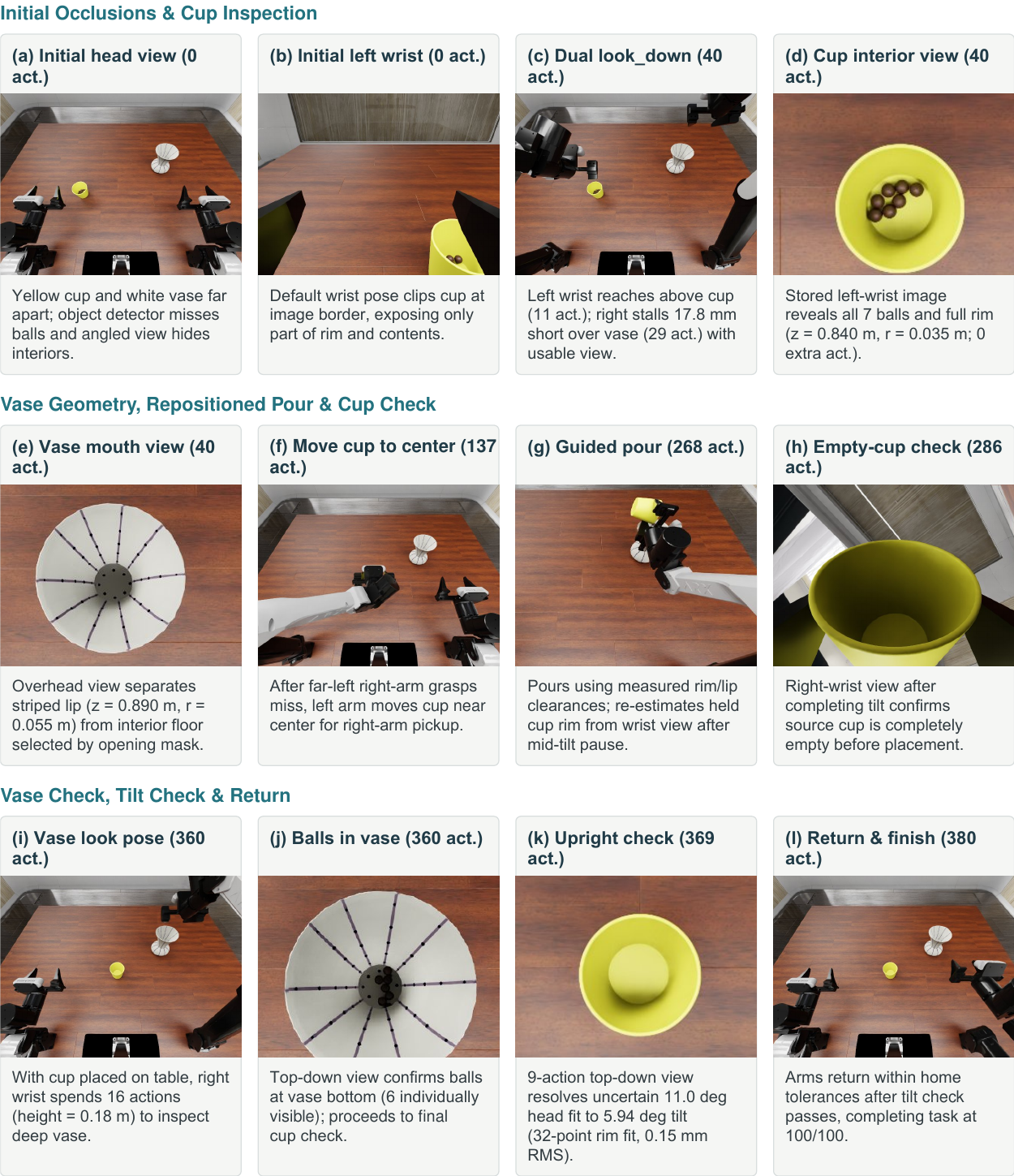}
  \caption{Active perception across a ball-pouring episode (380 of 600 native actions). (a--e) Because initial head and default wrist views cut off or block the insides of both containers, the agent spends 40 actions positioning both wrist cameras overhead, revealing all seven balls in the cup and separating the vase's top rim from its interior floor. (f--h) After moving the cup toward the workspace center, the agent pours, re-estimates the held rim mid-tilt, and verifies that the cup is empty. (i--l) Before returning home, two targeted wrist views (16 and 9 actions) confirm transferred balls inside the deep vase and refine an uncertain head-view tilt estimate ($11.0^\circ$) to a verified upright placement ($5.9^\circ$).}
  \label{fig:active-views}
\end{figure}

Figure~\ref{fig:active-views} traces how active wrist-camera positioning supports a complete ball-pouring episode from initial inspection through post-placement verification. At the start of the episode, object queries on the head view fail to detect the small balls inside the yellow cup, and the default left-wrist view cuts off the cup at the image border (Figure~\ref{fig:active-views}a--b). Before attempting a grasp, the agent calls \texttt{look\_down} with both arms: the left wrist moves $0.22\,\mathrm{m}$ above the cup in 11 actions, while the right wrist stops $18\,\mathrm{mm}$ short over the tall white vase after 29 actions yet captures a clear overhead view (Figure~\ref{fig:active-views}c). Without further robot motion, later programs reuse the cached left-wrist image to count all seven balls and fit the cup rim ($z = 0.840\,\mathrm{m}$, radius $0.035\,\mathrm{m}$; Figure~\ref{fig:active-views}d). On the cached right-wrist image, an initial opening mask selects the vase's interior floor, but the overhead view exposes the striped top lip directly, allowing a calibrated pixel-rim query to recover the true opening ($z = 0.890\,\mathrm{m}$, usable radius $0.055\,\mathrm{m}$; Figure~\ref{fig:active-views}e) and set the pouring clearance.

Active observation continues during pouring and final verification. Because the cup starts far to the left where two right-arm grasps miss, the left arm first moves the cup near the workspace center for the right arm to pick up (Figure~\ref{fig:active-views}f). After a $10^\circ$ trial tilt and an interrupted full tilt, the agent re-estimates the held cup's rim directly from its wrist camera instead of assuming a fixed grasp offset, completes the pour, and checks the right-wrist image to verify that the cup is empty before setting it down (Figure~\ref{fig:active-views}g--h). Once the cup is placed on the table, the head camera still cannot see inside the deep vase and gives an uncertain $11.0^\circ$ tilt estimate near the tilt threshold. Before finishing the episode, the agent spends 16 actions positioning the right wrist $0.18\,\mathrm{m}$ above the vase to confirm transferred balls on the bottom (with six individually visible in that view; Figure~\ref{fig:active-views}i--j), followed by 9 actions taking a top-down view $0.20\,\mathrm{m}$ above the placed cup, where a 32-point rim fit confirms a $5.9^\circ$ tilt resting flat on the table before both arms return in 380 total actions (Figure~\ref{fig:active-views}k--l).

Inspecting reduced runs under \emph{w/o Active view support} (Section~\ref{sec:ablation}) shows that when \texttt{observe}, \texttt{look\_down}, and related wrist-view helpers are disabled, the coding agent tries to compute manual \texttt{move\_to} camera poses from raw calibration, adding extra code and motion steps before failing on container checks or occluded cloth edges.

\subsection{Metric Perception and Re-Estimation Trace}\label{sec:case-perception}

\begin{figure}[htbp]
  \centering
  \includegraphics[width=1\linewidth]{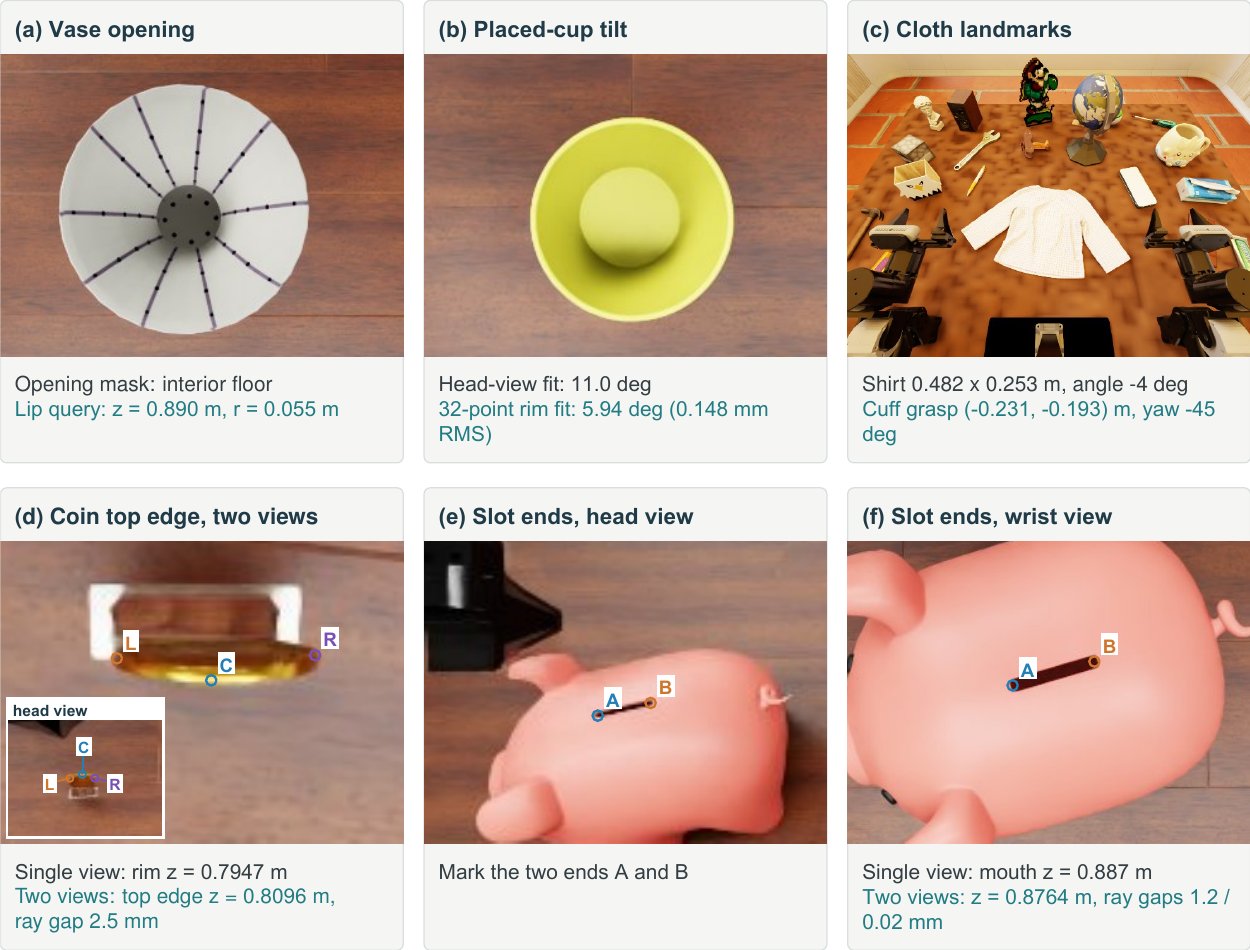}
  \caption{Intermediate outputs of KARD's metric perception tools across three recorded episodes (colored rings mark agent-selected pixels). (a) Overhead vase view: a pixel query on the striped lip separates the true opening from the interior floor selected by an opening mask. (b) Placed cup: a top-down 32-point rim fit resolves an uncertain $11.0^\circ$ head-view tilt estimate to $5.9^\circ$. (c) Randomized shirt: projecting landmarks onto the measured cloth plane converts visual corners into metric grasp poses and angles. (d) Upright coin: two-view top-edge triangulation corrects a $15\,\mathrm{mm}$ downward bias in the single-view rim estimate. (e--f) Piggy-bank slot: triangulating matched endpoints across head and wrist views places the slot opening $11\,\mathrm{mm}$ below the initial single-view surface estimate.}
  \label{fig:metric-tools}
\end{figure}

\begin{figure}[t]
  \centering
  \includegraphics[width=1\linewidth]{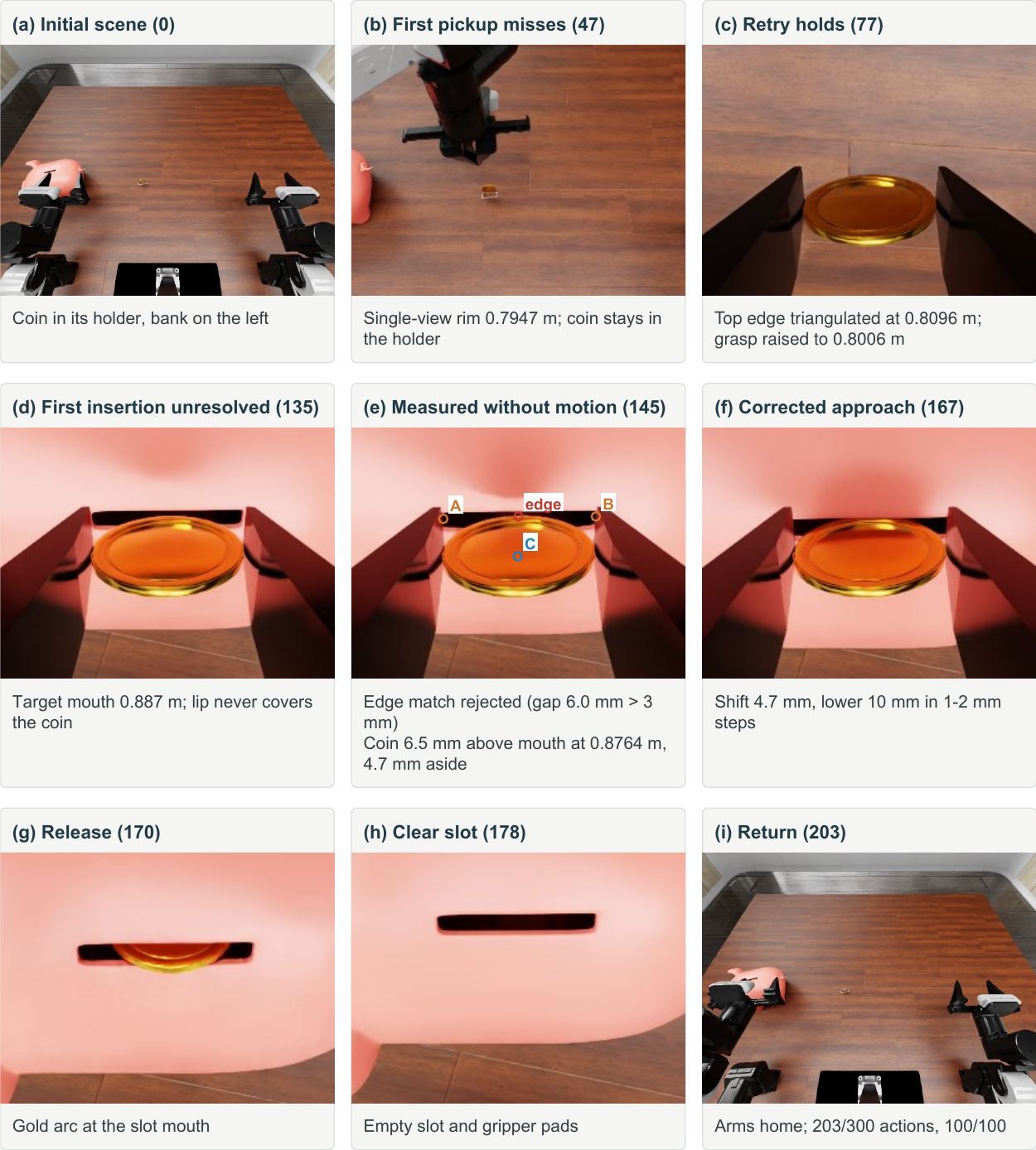}
  \caption{Metric perception and zero-motion re-estimation across a coin-insertion episode (203 of 300 native actions). (a--c) After a pickup based on single-view depth misses the upright coin, two-view top-edge triangulation raises the grasp height and secures the coin. (d--e) When the first insertion toward the single-view slot height ($0.887\,\mathrm{m}$) stops short, the agent re-triangulates the unobstructed slot from cached initial views ($0.876\,\mathrm{m}$), rejects an inconsistent lower-edge coin match ($6.0\,\mathrm{mm}$ ray gap), and projects the visible rim onto a disk plane through the triangulated coin center. (f--i) Applying the resulting $4.7\,\mathrm{mm}$ lateral and $10\,\mathrm{mm}$ vertical adjustments inserts and releases the coin before both arms return.}
  \label{fig:metric-case}
\end{figure}

Figure~\ref{fig:metric-tools} shows representative 3D measurements across episodes: separating a vase's top rim from its interior floor to set pour clearance (Figure~\ref{fig:metric-tools}a), checking whether a placed cup meets an upright-tilt threshold ($5.9^\circ$ from a top-down rim fit versus $11.0^\circ$ from an angled head view; Figure~\ref{fig:metric-tools}b), converting shirt landmarks into 3D grasp poses and angles on a cluttered table (Figure~\ref{fig:metric-tools}c), correcting a $15\,\mathrm{mm}$ monocular height underestimate on a thin upright coin ($2.5\,\mathrm{mm}$ ray gap; Figure~\ref{fig:metric-tools}d), and correcting an $11\,\mathrm{mm}$ vertical error on a narrow piggy-bank slot via two-view endpoint triangulation (ray gaps within $1.2\,\mathrm{mm}$; Figure~\ref{fig:metric-tools}e--f).

Figure~\ref{fig:metric-case} follows these tools through a complete coin-insertion episode (300-action limit), in which the robot must pick an upright coin from a holder and insert it into the narrow slot ($32.8 \times 4.7\,\mathrm{mm}$) of a curved piggy bank (Figure~\ref{fig:metric-case}a). Because a generic opening query on the head view fits the round body of the bank rather than the slot, the agent moves a wrist camera overhead, caches unobstructed head and wrist views, and intersects rays through the slot's visible endpoints with a local single-view depth surface, initially estimating the slot opening at $z = 0.887\,\mathrm{m}$. At the holder, a single-view ray intersection underestimates the coin's top edge ($0.795\,\mathrm{m}$), causing the first grasp to close too low (Figure~\ref{fig:metric-case}b). Marking the coin's top and side edges across the head and wrist views triangulates the top edge $15\,\mathrm{mm}$ higher ($0.810\,\mathrm{m}$; Figure~\ref{fig:metric-tools}d); raising the grasp height secures the coin on the retry (Figure~\ref{fig:metric-case}c).

The agent then carries the coin above the bank and delegates insertion to the local agent, which aligns the coin with the slot and lowers it in stages toward $0.887\,\mathrm{m}$. Because the wrist views never show the slot rim covering the coin's lower edge, the local agent lifts slightly while holding the coin and returns \texttt{unresolved} with 155 actions remaining (Figure~\ref{fig:metric-case}d). Without moving the robot, the task agent revisits the unobstructed views saved before pickup and triangulates both slot endpoints with \texttt{triangulate\_pixels} (Figure~\ref{fig:metric-tools}e--f); the two endpoints agree in height within $0.4\,\mathrm{mm}$ and place the slot opening at $0.876\,\mathrm{m}$, $11\,\mathrm{mm}$ below the single-view estimate. Measuring the held coin in its current pose (Figure~\ref{fig:metric-case}e), center triangulation succeeds cleanly, whereas direct triangulation of the lower edge produces a $6.0\,\mathrm{mm}$ ray gap (above the $3\,\mathrm{mm}$ threshold) and is rejected. Projecting the visible rim onto an upright disk plane centered on the triangulated point places the lower edge $6.5\,\mathrm{mm}$ above the newly measured slot opening and $4.7\,\mathrm{mm}$ off-center laterally. Starting from these updated offsets, the second local adjustment shifts $4.7\,\mathrm{mm}$ laterally and steps downward by $1$--$2\,\mathrm{mm}$ ($10\,\mathrm{mm}$ in total) until the wrist camera shows the slot rim covering the coin's lower edge (Figure~\ref{fig:metric-case}f), releases the coin cleanly, and returns both arms to their home poses in 203 actions (Figure~\ref{fig:metric-case}g--i).

\subsection{Budget-Aware Replanning Trace}\label{sec:case-budgets}

\begin{figure}[htbp]
  \centering
  \includegraphics[width=.85\linewidth]{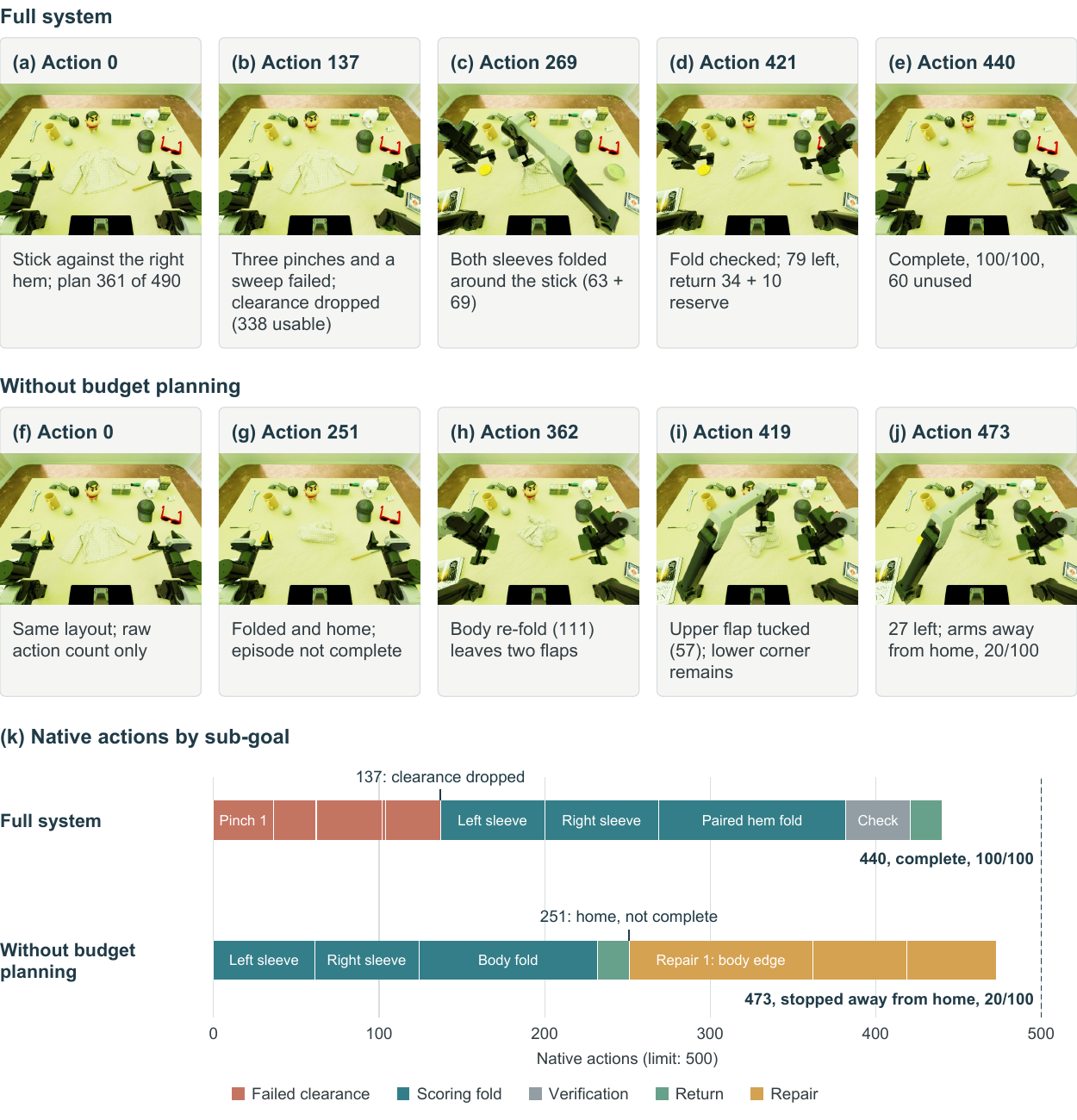}
  \caption{Comparison on the same randomized cloth-folding layout (500-action limit) with and without budget-aware planning. Top row, full system (440 actions, score 100/100): (a--b) after spending 137 actions on failed attempts to clear a wooden stick beside the right hem, the agent skips non-scoring clearance to preserve its fold budget; (c--e) it folds both sleeves and the body along adjusted paths, checks tolerances at action 421, and returns home with 60 actions unused. Bottom row, \emph{w/o Budget planning} (473 actions, score 20/100): (f--g) initial fold and return at action 251 do not meet completion tolerances; (h--j) three unbudgeted re-folding attempts use 222 actions until only 27 remain, ending with both arms away from home. (k) Per-stage native-action timeline for both runs.}
  \label{fig:budget-pair}
\end{figure}

Figure~\ref{fig:budget-pair} compares the full system against \emph{w/o Budget planning} on the same 500-action randomized cloth-folding layout, where a wooden stick lies next to the shirt's right hem along the default right-sleeve path (Figure~\ref{fig:budget-pair}a).

In the full system, the initial working plan budgets 361 native actions across clearing the stick (50), folding the left and right sleeves (95 and 75), lifting and placing the two hem corners (48 and 53), and returning home (40). Repeated attempts to clear the stick fail: two direct pinches slip off the round rod (36 and 26 actions), a bounded local-agent adjustment reaches its step limit without lifting the rod (40 actions, followed by a 2-action test lift), and an outward sweep spends 33 actions while leaving the stick beside the shirt (Figure~\ref{fig:budget-pair}b). At action 137, the budget tracker reports 363 actions remaining and 338 usable after subtracting the current return estimate and 10-action safety reserve, compared with 311 actions budgeted for the scoring folds and final return. Seeing that further retries would leave too few steps for the scoring stages, the agent skips optional clutter removal, shifts the right-cuff grasp roughly $25\,\mathrm{mm}$ inward to clear the stick, and routes the sleeve fold inside the shirt outline. Left and right sleeve folds then finish in 63 and 69 actions (Figure~\ref{fig:budget-pair}c), two-arm hem lift and placement take 113 actions, and moving both grippers clear for an unobstructed tolerance check takes 39 actions (Figure~\ref{fig:budget-pair}d). With 79 actions left against a 34-action return estimate plus the 10-action reserve, the agent returns both arms and finishes the episode at action 440 with full credit (Figure~\ref{fig:budget-pair}e).

Without budget planning, execution on the same layout unfolds differently after the initial fold (Figure~\ref{fig:budget-pair}f--j). Skipping the stick at the start, the agent finishes both sleeves, the body fold, and arm return by action 251, without meeting benchmark tolerances (Figure~\ref{fig:budget-pair}g). Seeing only 249 raw actions remaining, with no return estimate, usable margin, or per-stage cost record, the agent runs an unbudgeted sequence of local fixes: re-grasping and re-placing the folded body edge spends 111 actions and leaves two unfolded flaps (Figure~\ref{fig:budget-pair}h), tucking the upper flap takes 57 actions (Figure~\ref{fig:budget-pair}i), and adjusting the lower corner takes another 54 actions. At action 473, with 27 actions left, too few steps remain either to adjust the cloth again or to return both arms to their home poses, ending the episode with a score of 20/100 (Figure~\ref{fig:budget-pair}j--k).

\end{document}